\documentclass[10pt,letterpaper]{article}
\PassOptionsToPackage{nobottomtitles*}{titlesec}
\usepackage{mvplab}

\usepackage{amssymb}
\usepackage{pifont}
\usepackage[dvipsnames]{xcolor}
\usepackage{multirow}
\usepackage{fontawesome5}
\usepackage{colortbl}

\usepackage[breaklinks]{hyperref}

\usepackage[accsupp]{axessibility}

\usepackage[para]{footmisc}

\title{CountRnG: Make Every Training Sample Count in Unified 3D Reconstruction}
\shorttitle{CountRnG: Make Every Training Sample Count in Unified 3D Reconstruction}
\author{Zhelun~Shen\projectlead \and Junpeng~Jing \and Shangchen~Zhou \and Jiankang~Deng\corresponding}
\affiliation{MVP Lab \& Imperial College London}
\mvpdate{\today}
\projecturl{https://countrng.github.io/}
\githuburl{https://github.com/gallenszl/CountRnG}
\huggingfaceurl{}
\projectleader{Zhelun Shen}{szlgallen@gmail.com}
\correspondence{Jiankang Deng}{j.deng16@imperial.ac.uk}

\begin{document}

\begin{abstract}
Unified feed-forward 3D models recover complete 3D objects from sparse images
by jointly predicting geometry and appearance, yet training them is expensive
and 3D data are limited.
To use data and compute efficiently, we present CountRnG to make every
training sample count in two ways.
First, rather than learning appearance from scratch with a dense head, we
predict novel views in a pretrained image latent space to incorporate 2D
priors.
This design lets the network focus on cross-view mapping so each sample
contributes more.
Second, existing 3D scaling work counts only total training samples at a fixed
batch size, whereas we find that not all processed samples contribute
equally during training.
Based on this finding, we propose the Equivalent-Sample Law to convert batch
size and steps into \emph{equivalent samples}, showing that this single count
governs pose, depth, and rendering accuracy.
The law predicts final accuracy within 2.6\% error up to
3$\times$ the fitted budget and transfers to a new resolution or dataset
from one short run.
Experimentally, CountRnG outperforms leading unified and specialized methods,
improving pose accuracy over the second best method by 9\%, lowering source- and novel-view
depth error by 28\% and 25\%, reducing LPIPS by 24\%, and decreasing 3D
reconstruction error by 15\%.
\end{abstract}
\maketitle
\suppressfloats[t]

\begin{figure}[ht]
\centering
\includegraphics[width=0.98\textwidth]{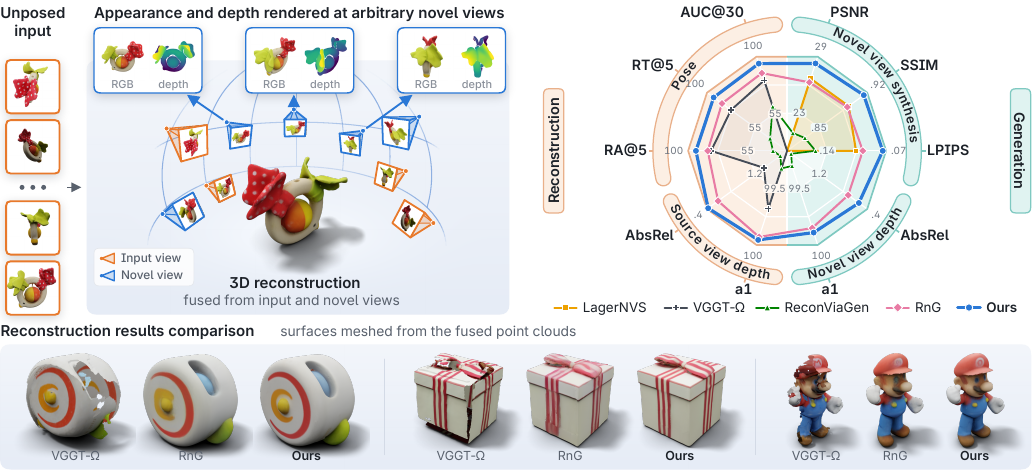}
\caption{\textbf{Feed-forward 3D reconstruction from unposed images.}
Given any number of unposed input views, our model renders appearance and depth at
arbitrary camera poses and fuses them into a 3D reconstruction (top left). It achieves
state-of-the-art results across multiple tasks (top right). Bottom: reconstruction
results comparison on diverse objects.}
\label{fig:teaser}
\end{figure}

\makeatletter
\renewcommand{\thefootnote}{\fnsymbol{footnote}}
\makeatother
\section{Introduction}
\label{sec:intro}

Recovering a complete 3D scene from a few images is a cornerstone of modern computer vision, supporting robotics~\cite{kitti}, augmented reality~\cite{cvd}, and large-scale digital content creation~\cite{trellis}.
Existing feed-forward methods approach this goal from two separate directions: feed-forward reconstruction models (\eg, VGGT~\cite{vggt}) recover the geometry of observed regions, and large view synthesis models (\eg, LVSM~\cite{lvsm}) render appearance at unseen viewpoints.
Because each direction solves only half of the problem, obtaining a full 3D scene requires chaining two separate models together.
Recently, RnG~\cite{rng} bridges this divide by unifying both tasks in a single network that generates appearance and geometry at arbitrary viewpoints, establishing a promising paradigm for complete 3D scene recovery.

Yet despite the promise of this unified paradigm, training such a model is computationally expensive and 3D data are limited, so effective training must make full use of the training samples.
In existing methods, training samples are under-utilized on two fronts.
First, existing models predict novel-view synthesis with a dense head~\cite{lagernvs,rng} that must learn appearance from scratch. As a result, each sample teaches the model too little, leaving rendered textures blurry and inaccurate.
Second, not all processed samples count equally during training: once the batch size grows large, part of the samples in each batch barely contribute.
Existing 3D scaling work~\cite{svsm} overlooks this effect and only considers total training samples at a fixed batch size, leaving it unknown how many samples a large batch wastes and what final accuracy the model will reach.

In this paper, we present CountRnG, which builds on the unified 3D model paradigm to make every training sample count along both fronts.
On the first front, we draw inspiration from latent diffusion models~\cite{ldm,rae} and predict novel-view appearance in a pretrained image latent space.
This formulation brings 2D appearance priors learned from large-scale image collections into feed-forward 3D reconstruction without any additional 3D data.
Instead of learning how to synthesize novel-view textures from scratch, the network can focus on learning the mapping across views, letting each training sample contribute more.
As a result, the benefit is not limited to rendering: camera pose and depth estimation improve as well, revealing that these 3D tasks are complementary and confirming the value of solving them within a unified network.

On the second front, we find that rendering, depth, and pose quality depend not on the total training samples (\ie, batch size $\times$ training steps), but on the number of samples that effectively contribute to training, which we call \emph{equivalent samples}.
Building on this finding, we propose the Equivalent-Sample Law, to our knowledge the first scaling law for feed-forward 3D reconstruction that disentangles batch size from training steps.
By converting any combination of batch size and training steps into equivalent samples, the law quantifies how many samples a larger batch wastes and how many steps it saves, showing how to split a given budget between the two.
Moreover, the law predicts what final accuracy the model will reach: it predicts the outcome of runs up to 3$\times$ the fitted budget within 2.6\% error on every task, and transfers to new training resolution \& data with a single short run.
Practitioners can therefore choose a training recipe in advance and know its final performance before training, instead of searching by trial and error.

Experimentally, CountRnG achieves state-of-the-art performance across all evaluated tasks, including camera pose estimation, depth estimation, and novel view synthesis (Fig.~\ref{fig:teaser}, top right).
It consistently outperforms the unified baseline RnG~\cite{rng} across all metrics, as well as leading methods from other paradigms—including geometric foundation models (VGGT-$\Omega$~\cite{vggtomega}), view synthesis models (LagerNVS~\cite{lagernvs}), and generative methods (ReconViaGen~\cite{reconviagen}).
Visually, VGGT-$\Omega$ recovers only visible surfaces and leaves unseen parts missing, and RnG completes the 3D shape but blurs fine textures such as the gift-box stripes, whereas CountRnG reconstructs complete and faithful 3D objects (Fig.~\ref{fig:teaser}, bottom).
Beyond synthetic objects, CountRnG also generalizes to real-world benchmarks (uCO3D~\cite{uco3d} \& CO3D~\cite{co3d}) and in-the-wild captures, matching or surpassing real-world specialists in a single unified model (Appendix~\ref{sec:supp_real_data}).
\textit{More detailed visual comparisons are provided on our \href{https://countrng.github.io/}{project page}}.
We summarize our main contributions as follows:
\begin{itemize}
  \item \textbf{Latent prediction for unified 3D models.} We formulate novel view rendering as prediction in a pretrained latent space, letting the network focus on learning multi-view geometric correspondence and improving all three tasks.
  \item \textbf{Equivalent-Sample Law.} We derive, to our knowledge, the first scaling law for feed-forward 3D models that disentangles batch size from training steps via shared equivalent samples, enabling recipe selection and performance prediction before large-scale training.
  \item \textbf{State-of-the-art performance.} Combining both designs, CountRnG achieves the best accuracy across all tasks over both unified and specialized leading methods.
\end{itemize}

\section{Related Work}
\label{sec:related_work}
\noindent\textbf{3D Reconstruction and View Synthesis.}
Recovering a 3D scene from sparse images broadly follows two paradigms depending on whether a method predicts in the 2D image space or directly in 3D space.
In the 2D paradigm, models predict per-view attributes on the image plane and back-project them into 3D: 3D geometric foundation models~\cite{dust3r,mast3r,must3r,vggt,pi3} only predict camera poses and pixel-aligned geometry for the input views, large view synthesis models~\cite{lvsm,svsm,rayzer,lagernvs} only synthesize appearance at novel viewpoints, and RnG~\cite{rng} unifies both in a single network.
In the 3D paradigm, models instead output a complete 3D representation, either in a single forward pass with large reconstruction models~\cite{lrm,pflrm,wei2024meshlrm,chen2024lara,lsrm} or via diffusion-based generative methods~\cite{reconviagen,shabanov2026freerange,duan2026gensfm}.
Building on the unified 2D paradigm~\cite{rng}, CountRnG predicts novel-view appearance in a pretrained image latent space~\cite{ldm,rae}, outperforming representative approaches from both paradigms.

\begin{figure*}[t]
  \centering
  \includegraphics[width=0.99\linewidth]{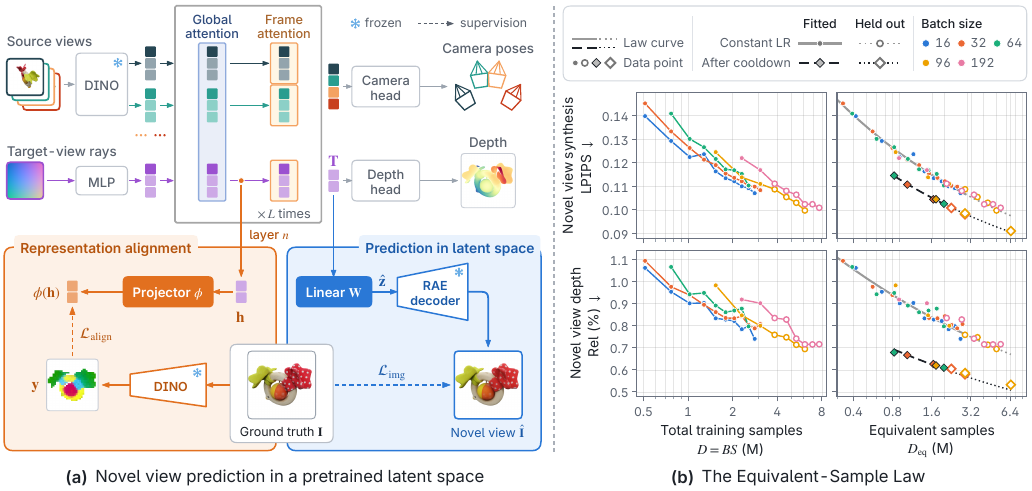}
 \vspace{-0.1in}
  \caption{(a) \textbf{Network architecture of the proposed method.} CountRnG predicts novel views in a pretrained latent space using two-level supervision ($\mathcal{L}_{\mathrm{img}}$ and $\mathcal{L}_{\mathrm{align}}$).
  (b) \textbf{All batch sizes follow the equivalent samples}.
  Novel view synthesis (top) and novel view depth (bottom) on GSO, plotted against the total training samples $D$ (left) and the equivalent samples $D_{\mathrm{eq}}$ (right).
  }
  \label{fig:overview}
 \vspace{-0.1in}
\end{figure*}

\noindent\textbf{Scaling Laws in 3D.}
Scaling laws describe how the test error falls as a power law in the resources spent on training.
These laws were established for large language models (LLMs) by Kaplan et al.~\cite{kaplan2020scaling}, becoming a standard tool for planning LLM pre-training.
Since then, LLM scaling laws have developed along three lines: how large a model to train and on how much data~\cite{hoffmann2022training,muennighoff2023scaling}, how to set the batch size for a given budget~\cite{mccandlish2018empirical,bi2024deepseek,zhang2024cbs,bergsma2025powerlines,schaipp2026}, and how the loss evolves along the learning-rate schedule, including its final decay~\cite{hu2024minicpm,hagele2024scaling,tissue2025scaling,luo2025multipower,li2025functional,qiu2025scaling}.
In 3D vision, however, SVSM~\cite{svsm} and VGGT-$\Omega$~\cite{vggtomega} study only the first line at a fixed batch size. Our Equivalent-Sample Law addresses the remaining two by disentangling batch size from training steps and modeling the learning-rate cooldown.

\section{Method}
An overview of our method is shown in Fig.~\ref{fig:overview}.
Given arbitrary unposed source images and queried target-view rays, our network builds on the unified architecture of RnG~\cite{rng} (Fig.~\ref{fig:overview}(a), top): a frozen DINO encoder~\cite{dinov2} extracts source-view tokens and an MLP embeds the queried target-view rays.
These tokens are jointly processed by $L$ alternating global and frame attention layers to fuse multi-view features, followed by camera, depth, and RGB heads to recover the camera poses and depth of the source views and synthesize the appearance and depth of the novel views.
Within this unified paradigm, we make full use of the training samples in two ways.
First, we move novel view prediction into a pretrained image latent space so that each sample contributes more (Fig.~\ref{fig:overview}(a), bottom; Sec.~\ref{sec:latent}).
Second, we derive the Equivalent-Sample Law to count the samples that effectively contribute to training (Fig.~\ref{fig:overview}(b); Sec.~\ref{sec:law}).

\subsection{Prediction in Latent Space}
\label{sec:latent}
Existing feed-forward models~\cite{rng,lvsm} regress the pixels of a novel view with a dense prediction head, \eg, DPT~\cite{dpt}.
Such a head must learn appearance synthesis from scratch on limited 3D data and thus tends to produce over-smoothed textures.
Following latent diffusion models~\cite{ldm,rae}, we instead predict novel views in a pretrained image latent space (Fig.~\ref{fig:overview}(a), bottom right), whose decoder brings in 2D appearance priors learned from large-scale image collections.

Specifically, since our model is built on DINOv2 features~\cite{dinov2}, we adopt the decoder of the Representation Autoencoder (RAE)~\cite{rae}, which is likewise built on DINO features and trained on ImageNet to reconstruct images from them.
Moreover, the target-view tokens $\mathbf{T}$ output by our backbone and the latents expected by this decoder are normalized differently.
To bridge them, a linear layer $\mathbf{W}$ predicts, for each token in $\mathbf{T}$, a normalized latent $\hat{\mathbf{z}}$ of the same image patch, which a fixed scale $\boldsymbol{\sigma}$ and shift $\boldsymbol{\mu}$ then map to the statistics the decoder was trained on.
Finally, the frozen decoder $\mathrm{Dec}$ renders the novel view:
\begin{equation}
  \hat{\mathbf{I}} = \mathrm{Dec}\bigl(\boldsymbol{\sigma} \odot \hat{\mathbf{z}} + \boldsymbol{\mu}\bigr), \quad \text{in which} \quad \hat{\mathbf{z}} = \mathbf{W}\mathbf{T},
  \label{eq:latent}
\end{equation}
where $\odot$ denotes element-wise multiplication.

This design leaves a key choice in a unified network: whether to supervise the prediction on the latent $\hat{\mathbf{z}}$ or on the decoded image $\hat{\mathbf{I}}$.
Latent diffusion models take the former~\cite{ldm,rae}, but in our network the same backbone also serves geometry and pose estimation, whose losses are computed on the image space.
We find that supervising the latent, alone or with the image, degrades all three tasks (Tab.~\ref{tab:ablation_study}), suggesting that supervision in a different space conflicts with these losses.
We therefore supervise rendering at two levels.
First, like geometry and pose, rendering is supervised on its output.
Specifically, we compare the decoded view $\hat{\mathbf{I}}$ with the ground truth $\mathbf{I}$ using the mean squared error (MSE) and a perceptual loss $\mathcal{L}_{\mathrm{perc}}$~\cite{chen2017photographic,johnson2016perceptual}:
\begin{equation}
  \mathcal{L}_{\mathrm{img}} = \mathrm{MSE}(\hat{\mathbf{I}}, \mathbf{I}) + \lambda_{\mathrm{perc}}\, \mathcal{L}_{\mathrm{perc}}(\hat{\mathbf{I}}, \mathbf{I}).
  \label{eq:img}
\end{equation}
Second, since the image loss $\mathcal{L}_{\mathrm{img}}$ in Eq.~\eqref{eq:img} reaches the backbone only indirectly, through the frozen decoder, we further guide the backbone features directly with a soft representation alignment loss~\cite{repa} (Fig.~\ref{fig:overview}(a), bottom left).
Specifically, a learnable projector $\phi$ maps the target-view tokens $\mathbf{h}$ at the $n$-th layer, an intermediate layer of the backbone, to the feature space of a frozen DINO encoder~\cite{simeoni2025dinov}, and we minimize
\begingroup\addtolength{\abovedisplayskip}{-0.05in}%
\addtolength{\belowdisplayskip}{-0.05in}
\begin{equation}
  \mathcal{L}_{\mathrm{align}} = -\,\mathrm{sim}\bigl(\mathbf{y}, \phi(\mathbf{h})\bigr),
  \label{eq:align}
\end{equation}
\endgroup
where $\mathbf{y}$ denotes the DINO features of the ground-truth novel view and $\mathrm{sim}(\cdot,\cdot)$ is the cosine similarity, computed at each patch and averaged over all patches.
As the novel view is never observed, matching its DINO features requires the backbone to infer what the view contains already in its intermediate layers, giving it a direct training signal that the pixel loss alone cannot provide.
Meanwhile, this intermediate supervision still leaves the remaining layers free to fit the losses shared with the other tasks.
Keeping the depth loss $\mathcal{L}_{\mathrm{depth}}$ and the camera loss $\mathcal{L}_{\mathrm{cam}}$ of RnG~\cite{rng} unchanged, we obtain the final loss
\begingroup\addtolength{\abovedisplayskip}{-0.05in}%
\begin{equation}
  \mathcal{L} = \lambda_{\mathrm{img}} \mathcal{L}_{\mathrm{img}} + \lambda_{\mathrm{align}} \mathcal{L}_{\mathrm{align}} + \lambda_{\mathrm{depth}} \mathcal{L}_{\mathrm{depth}} + \lambda_{\mathrm{cam}} \mathcal{L}_{\mathrm{cam}},
  \label{eq:loss}
\end{equation}
\endgroup
where $\lambda_{(\cdot)}$ balance the four loss terms.

\subsection{Equivalent-Sample Law}
\label{sec:law}
To guide compute allocation, we seek a scaling law that predicts the test error $t_k$ of each task $k$ (\ie, novel view synthesis, depth estimation, and camera pose estimation) from the batch size $B$ and the number of training steps $S$, which together give $D = B \times S$ total training samples.

A natural starting point is the additive law proposed for LLM pre-training~\cite{schaipp2026}, which models the test error across model size $N$, batch size $B$, and training steps $S$.
Since our work focuses on the relationship between $B$ and $S$ at a fixed model size $N$, the model-size power-law term $A_N\, N^{-\alpha_N}$ is constant and can be absorbed into the irreducible error $E$:
\begingroup\addtolength{\abovedisplayskip}{-0.15in}%
\addtolength{\belowdisplayskip}{-0.05in}
\begin{align}
  t(N, B, S) &= E^{\infty} + A_N\, N^{-\alpha_N} + A_B\, B^{-\alpha_B} + A_S\, S^{-\alpha_S} \nonumber \\
             &= E + A_B\, B^{-\alpha_B} + A_S\, S^{-\alpha_S},
  \label{eq:additive}
\end{align}
\endgroup
where $E^{\infty}$ is the irreducible error of an infinitely large model, $E = E^{\infty} + A_N\, N^{-\alpha_N}$ is the irreducible error at the fixed model size $N$, and $(A_N, \alpha_N)$, $(A_B, \alpha_B)$, and $(A_S, \alpha_S)$ are the coefficients and exponents of the three power-law terms.
However, this additive law fails in our fields in two ways: 1) at a fixed sample budget $D$, it predicts an intermediate optimal batch size, whereas in our runs allocating the budget to the smallest batch size with the longest training steps is consistently optimal; 2) at the same training step, it keeps the error gap between two batch sizes constant throughout training, whereas the measured gaps decrease as training proceeds.

Both failures point to a key insight: model performance is governed not by the total training samples $D$, but by the number of samples that effectively contribute to training, which we call \emph{equivalent samples} $D_{\mathrm{eq}}$.
Specifically, stochastic optimization studies reveal two properties of mini-batch training:
(i) \emph{batch-size discounting}: a larger batch averages more per-sample gradients in a single backward pass, so once $B$ exceeds a critical batch size $B_{\mathrm{crit}}$, extra samples mostly average out already-suppressed gradient noise and add little new information~\cite{mccandlish2018empirical,kaplan2020scaling}; and
(ii) \emph{critical batch growth}: as training progresses and the gradient signal weakens relative to sample noise, averaging larger batches becomes increasingly effective, causing $B_{\mathrm{crit}}$ to grow during training~\cite{mccandlish2018empirical,bergsma2025powerlines}.
Motivated by these two properties, we propose the \emph{Equivalent-Sample Law}: we formulate the equivalent samples by discounting the total training samples $D$ as $D_{\mathrm{eq}} = D/(1 + B/B_{\mathrm{crit}})$, parameterize the growing threshold as $B_{\mathrm{crit}} = b_0 (D_{\mathrm{eq}}/D_0)^{\kappa}$ directly in terms of $D_{\mathrm{eq}}$, and model each task's error $t_k$ as a power law in $D_{\mathrm{eq}}$:
\begingroup\addtolength{\abovedisplayskip}{-0.1in}%
\addtolength{\belowdisplayskip}{-0.05in}
\begin{align}
  t_k(B, S) &= E_k + C_k \left( \frac{D_{\mathrm{eq}}}{D_0} \right)^{-\gamma_k}, \label{eq:law} \\
\intertext{in which}
 \vspace{-0.1in}
  D_{\mathrm{eq}} &= \frac{BS}{1 + B / B_{\mathrm{crit}}}, \nonumber \\
  B_{\mathrm{crit}} &= b_0 \left( \frac{D_{\mathrm{eq}}}{D_0} \right)^{\kappa}, \nonumber
\end{align}
\endgroup
where $b_0$ is the critical batch size at a reference sample count $D_0$, $\kappa$ governs how fast $B_{\mathrm{crit}}$ grows with $D_{\mathrm{eq}}$, the pair $(b_0, \kappa)$ is shared across all tasks, and $E_k$, $C_k$, and $\gamma_k$ are the irreducible error, coefficient, and exponent of task $k$.
Since $D_{\mathrm{eq}}$ appears on both sides of the equivalent-sample relation, we solve for $D_{\mathrm{eq}}$ numerically.

Fig.~\ref{fig:overview}(b) verifies the effectiveness of the proposed law.
Plotted against total training samples $D$ (left), the five batch sizes trace five separate curves with no common trend.
Plotted against equivalent samples $D_{\mathrm{eq}}$ (right), these five curves align onto a single curve for each task.

Following recent LLM pre-training~\cite{hu2024minicpm,hagele2024scaling}, we keep the learning rate constant and decay it only in a final cooldown phase.
Eq.~\eqref{eq:law} describes the constant-learning-rate phase, so what remains is to model the error drop from the cooldown.
Optimization theory shows that a constant learning rate introduces stochastic-gradient noise that vanishes when the learning rate decays~\cite{zhang2019nqm,qiu2025scaling,luo2025multipower}, and that this noise has two components~\cite{li2025functional}: a stationary floor that is absorbed into the irreducible error $E_k$~\cite{zhang2019nqm}, and a decaying part proportional to the current reducible error~\cite{qiu2025scaling}.
Motivated by this theoretical insight, we model the post-cooldown error by lowering the irreducible error by a constant $\delta_k$ and reducing the current reducible error $t_k(B, S) - E_k$ by a fraction $\rho_k \in [0, 1]$:
\begin{equation}
  t_k^{\mathrm{cool}}(B, S) = t_k(B, S) - \min(\delta_k, E_k) - \rho_k\,\bigl(t_k(B, S) - E_k\bigr),
  \label{eq:cool}
\end{equation}
where $S$ counts all steps including the cooldown, $t_k(B, S)$ is the constant-learning-rate error predicted by Eq.~\eqref{eq:law} at step $S$, and $\min(\delta_k, E_k)$ ensures that the constant drop never exceeds $E_k$.

Empirically, in Fig.~\ref{fig:overview}(b) (right), the post-cooldown measurements across batch sizes align closely with Eq.~\eqref{eq:cool} for both fitted (filled) and held-out points (hollow diamonds).
This alignment confirms that Eq.~\eqref{eq:cool} predicts post-cooldown error at unseen, larger budgets.

\begin{figure*}[t]
  \centering
  \includegraphics[width=\textwidth]{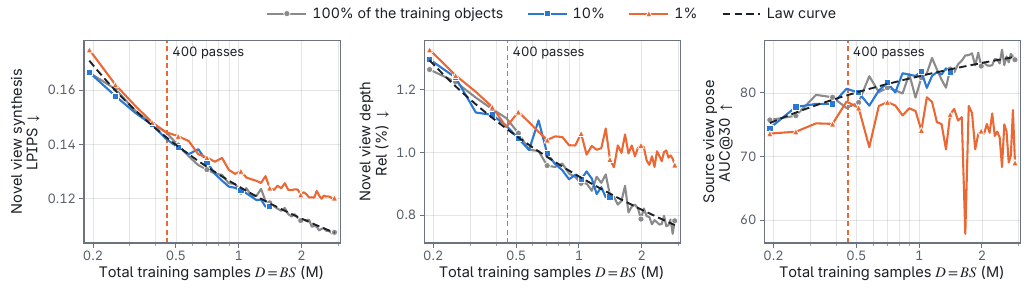}
  \vspace{-0.3in}
  \caption{\textbf{Equivalent-Sample Law under data repetition.} We
    compare trajectories trained on 100\%, 10\%, and 1\% of the training
    objects at $B = 16$ alongside our scaling-law prediction (\textit{Law curve})
    across total training samples $D = B S$. The vertical dashed line
    marks 400 passes per object on the 1\% trajectory, beyond which
    performance diverges from the law.}
  \label{fig:data_rep}
  \vspace{-0.1in}
\end{figure*}

\noindent\textbf{Law under data repetition.}
Unlike single-pass LLM pre-training, 3D reconstruction has far fewer unique objects $U$ than total training samples $D = B S$, so each object must be sampled across many passes.
To test whether our Equivalent-Sample Law holds under such repetition, Fig.~\ref{fig:data_rep} compares trajectories trained on 100\% ($U = 113{,}525$), 10\% ($U = 11{,}353$), and 1\% ($U = 1{,}135$) of the training objects at a fixed batch size $B = 16$ and constant learning rate (Sec.~\ref{sec:exp_setting}), where $D = B S$ directly sets the passes per object $B S / U$.
Fig.~\ref{fig:data_rep} shows two clear regimes.
First, within 150 passes, repetition causes negligible degradation: across 17--124 passes, the 10\% trajectory closely follows both the 100\% trajectory and the law curve, differing from the 100\% run by at most 0.5\% on average across novel view synthesis (LPIPS), depth (Rel), and pose (AUC@30).
Second, up to 400 passes, the 1\% trajectory (169--395 passes) degrades by only 1.6\% on LPIPS, 1.4\% on depth Rel, and 3.2\% on pose AUC@30 on average.
Beyond 400 passes (vertical dashed line), however, the 1\% trajectory progressively diverges from the law curve on every task, reaching 11.4\% on LPIPS, 27.1\% on depth Rel, and 15.3\% on pose AUC@30 at 2,030--2,537 passes.

From these two regimes, the number of unique 3D objects $U$ required for a target training budget $D = B S$ must satisfy
\begingroup\addtolength{\abovedisplayskip}{-0.08in}%
\addtolength{\belowdisplayskip}{-0.08in}
\begin{equation}
  U \ge \frac{B S}{P_{\max}},
  \label{eq:unique_objects}
\end{equation}
\endgroup
where $P_{\max}$ is the maximum allowed passes per object.
Setting $P_{\max} = 150$ keeps degradation negligible, whereas $P_{\max} = 400$ reduces the required dataset size by $2.7\times$ at a mild accuracy cost.
Our final training setting uses 67 passes per object (Sec.~\ref{sec:experiments}), well within the negligible-degradation regime.
Interestingly, this 150--400-pass tolerance is two orders of magnitude higher than in LLM pre-training, which begins to degrade after about 4 epochs~\cite{muennighoff2023scaling}.
In Appendix~\ref{sec:supp_data_repetition}, we further verify that multi-view combination diversity accounts for this difference.

\noindent\textbf{Summary.}
Taken together, our Equivalent-Sample Law establishes three practical properties:
\begin{itemize}
  \item \textbf{All tasks follow the equivalent samples}, enabling the law to quantify how many samples a larger batch wastes and how many steps it saves, thereby identifying the optimal training recipe under a fixed budget.
  \item \textbf{The law is predictive and transferable}: using Eq.~\eqref{eq:cool}, it predicts the final performance of larger budgets before training and transfers to new training resolution \& data of the same network.
  \item \textbf{The law determines the required dataset size}: because multi-pass training holds up to 150--400 passes per object, Eq.~\eqref{eq:unique_objects} gives the minimum unique 3D objects to prepare before training for a target budget $D = B S$.
\end{itemize}

\noindent\textbf{Extension to model size.}
In Eq.~\eqref{eq:law}, our experiments fine-tune a single model, so the
model size $N$ is fixed and absorbed into $E_k$.
Since model-size scaling has been observed in 3D vision~\cite{svsm}
and critical batch size depends mainly on data rather than model
size~\cite{zhang2024cbs,bergsma2025powerlines}, Eq.~\eqref{eq:law}
should naturally extend by adding a Chinchilla-style model-size
term~\cite{hoffmann2022training} while keeping $D_{\mathrm{eq}}$
unchanged:
\begingroup\addtolength{\abovedisplayskip}{-0.1in}%
\addtolength{\belowdisplayskip}{-0.05in}
\begin{equation}
  t_k(N, B, S) = E_k^{\infty} + A_k N^{-\alpha_k} + C_k \left( \frac{D_{\mathrm{eq}}}{D_0} \right)^{-\gamma_k},
  \label{eq:law_n}
\end{equation}
\endgroup
where $E_k^{\infty}$ is the irreducible error of an infinitely large
model, and $A_k$ and $\alpha_k$ are the coefficient and exponent of the
model-size term for task $k$.
\section{Experiments}
\label{sec:experiments}
 
\begin{table*}[t]
\centering
\caption{\textbf{Quantitative comparison.} We evaluate the reconstruction and generation ability of all models on the GSO dataset at 256$\times$256 resolution. `—' means that the model is not capable of delivering that result.}
 \vspace{-0.1in}
\setlength{\tabcolsep}{4pt}
\resizebox{0.96\linewidth}{!}{
\begin{tabular}{ c  c | ccc | cc | cc | ccc | c} \toprule
 & & \multicolumn{5}{c|}{\textit{Reconstruction}} & \multicolumn{5}{c|}{\textit{Generation}} & \textit{Complete} \\
 
 & & \multicolumn{3}{c|}{Pose} &
   \multicolumn{2}{c|}{Source View Depth} & 
   \multicolumn{2}{c|}{Novel View Depth} & 
   \multicolumn{3}{c|}{Novel View Synthesis} &
   \textit{3D}
   \\

 & & RA@5$\uparrow$ & RT@5$\uparrow$ & AUC@30$\uparrow$ &
     Rel$\downarrow$ & a1$\uparrow$ & Rel$\downarrow$ & a1$\uparrow$ &
     PSNR$\uparrow$ & SSIM$\uparrow$ & LPIPS$\downarrow$ & CD$\downarrow$ \\ 
    
\midrule

 \multirow{5}{*}{\textit{posed}} &
 LVSM~\cite{lvsm}  & \multicolumn{3}{c|}{\multirow{5}{*}{{\textit{camera poses are known}}}} &
 --- & --- & --- & --- & 
 27.522 & 0.902 & 0.0895 
& --- \\

 & LagerNVS~\cite{lagernvs} & & & &
 --- & --- & --- & --- &
 27.312 & 0.899 & 0.1020
 & --- \\
 
 & LGM~\cite{lgm}  & & & &  
 13.704 & 85.646 & 16.804 & 82.205 & 
 16.677 & 0.751 & 0.2248 
 & 0.1130 \\
 
 & Matrix3D~\cite{matrix3d}  & & & &  
 ~~8.782 & 95.383 & ~~8.897 & 93.858 & 
 19.941 & 0.803 & 0.1684 
 & 0.0580 \\ 

 & LSRM~\cite{lsrm} & & & & 
 ~~1.255 & 99.369 & ~~2.122 & 98.629 & 
 24.669 & 0.900 & 0.0940 & 0.0102\\
 
 \midrule
 
 \multirow{9}{*}{\textit{unposed}} 
 & MUSt3R~\cite{must3r} & 21.683 & 21.683 & 33.490 &
 10.941 & 92.663 & — & — & — & — & — & 0.7757 \\
 
& VGGT~\cite{vggt}  & 74.239 & 65.680 & 77.234 &
             ~~5.960 & 97.723 & — & — & 
             — & — & — 
              & 0.0260 \\
              
& VGGT~\cite{vggt} + LVSM~\cite{lvsm}  & 74.239 & 65.680 & 77.234 &
             ~~5.960 & 97.723 & — & — & 
             19.394 & 0.796 & 0.1980 
              & 0.0260 \\

& VGGT-$\Omega$~\cite{vggtomega}  & 82.621 & 77.573 & 81.165 &
             ~~2.903 & 99.679 & — & — & 
             — & — & — 
              & 0.0184 \\

& LagerNVS~\cite{lagernvs}  & — & — & — &
             — & — & — & — & 
             26.671 & 0.893 & 0.1055 
              & — \\
             
 & Matrix3D~\cite{matrix3d}  & 43.770 & 65.922 & 66.389 & 
               ~~9.430 & 92.261 & ~~9.964 & 90.282 & 
               18.736 & 0.786 & 0.1930 
                & 0.0670\\

 & ReconViaGen~\cite{reconviagen}  & 23.301 & 34.854 & 60.324 & 
               10.720 & 90.832 & 12.127 & 89.336 & 
               19.060 & 0.799 & 0.1545 
                & 0.0149\\
               
 & RnG~\cite{rng} & 85.146 & 86.019 & 86.942 & 
          ~~0.584 & 99.929  & ~~0.717 & 99.850 & 
         26.276 & 0.891 & 0.0975 
          & 0.0067 \\
 & CountRnG (\textbf{Ours}) & \textbf{94.078} & \textbf{93.786} & \textbf{94.511} & 
          ~~\textbf{0.419} & \textbf{99.955} & ~~\textbf{0.539} & \textbf{99.890} & 
         \textbf{28.282} & \textbf{0.915} & \textbf{0.0740} 
          & \textbf{0.0057} \\
\bottomrule

\end{tabular}
} 
\label{tab:main_comparison}
\vspace{-0.1in}
\end{table*}

\subsection{Experimental Details}
\noindent\textbf{Dataset and evaluation.}
We use the same training data and evaluation setup as RnG~\cite{rng}, training on 113.5K filtered Objaverse~\cite{objaverse,lgm} objects and evaluating on 1,030 GSO~\cite{gso_dataset} objects with 4 randomly sampled source views and 10 target views across pose, depth, novel view synthesis, and complete 3D geometry (Tab.~\ref{tab:main_comparison}).
Comparisons cover representative \textit{posed} and \textit{unposed} methods across the paradigms in Sec.~\ref{sec:related_work}. LagerNVS~\cite{lagernvs} is retrained on our training data using their official code for a fair comparison.

\begin{figure*}[t]
  \centering
  \includegraphics[width=0.98\textwidth]{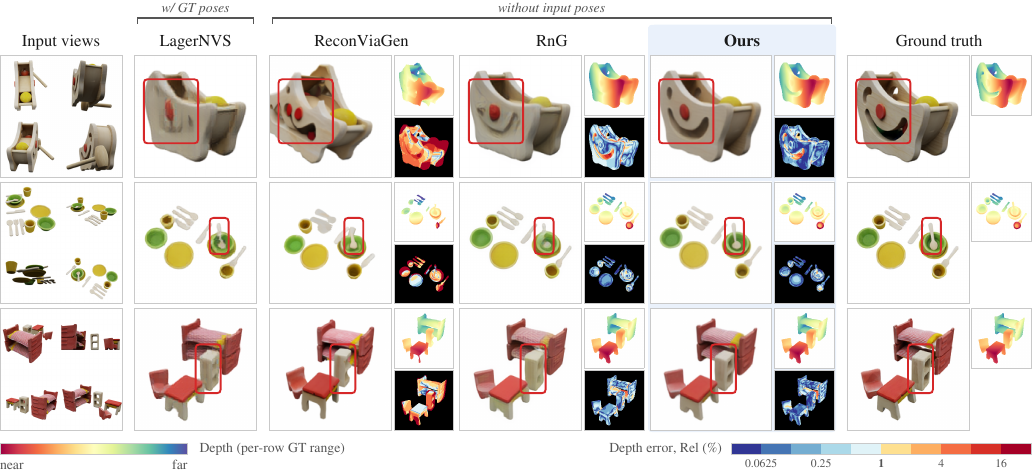}
\vspace{-0.15in}
\caption{\textbf{Qualitative comparison of novel view synthesis and novel view depth on GSO.}
For each method, we show the rendered novel view (large), the predicted depth (top right), and the depth error (bottom right).
In the error maps, blue denotes relative errors below 1\%, and yellow to red denotes larger errors.
LagerNVS predicts RGB only, so its depth is not shown.}
  \label{fig:qual_nvs}
\vspace{-0.1in}
\end{figure*}

\noindent\textbf{Implementation details.} We train on 16 H200 GPUs for 119K steps with a total batch size of 64 (7.62M samples). The learning rate warms up linearly to $1.5\times10^{-4}$ over the first 3K steps, stays constant until 96K steps, and then decays to zero over the last 23K steps with the $1-\sqrt{\cdot}$ schedule~\cite{hagele2024scaling}. The losses follow RnG~\cite{rng}, except for an additional feature alignment loss with a weight of 0.5, which aligns the features of the target views at the 8th of the 24 aggregator layers with DINO~\cite{simeoni2025dinov} features. For the Equivalent-Sample Law experiments, the learning rate is adjusted with the square root of the batch size~\cite{malladi2022sdes}. For a fair comparison with prior methods, the model is trained and evaluated at 256$\times$256 resolution. More experimental details are provided in Appendix~\ref{sec:supp_details}.

\subsection{Comparison with Existing Methods}
\label{sec:exp_comparison}
Our model achieves the best result on every metric in Tab.~\ref{tab:main_comparison}, outperforming specialized models even on the tasks they are built for.
From four unposed input views, it estimates substantially more accurate camera poses and source-view depth than 3D geometric foundation models (MUSt3R~\cite{must3r}, VGGT~\cite{vggt}, and VGGT-$\Omega$~\cite{vggtomega}), and renders higher-quality novel views than view synthesis specialists (LVSM~\cite{lvsm} and LagerNVS~\cite{lagernvs}) even when they are given ground-truth camera poses; chaining these two types of specialists (\textit{VGGT + LVSM}) still leaves a large performance gap due to pose error propagation.
Among methods that output a complete 3D object, our model likewise outperforms posed large reconstruction models (LSRM~\cite{lsrm}) as well as unposed generative methods (Matrix3D~\cite{matrix3d} and ReconViaGen~\cite{reconviagen}), which struggle to align with the ground truth in pixel space and thus incur large errors.
Compared with the second-best method RnG~\cite{rng}, our model improves on every metric: pose AUC@30 rises by 9\%, depth Rel drops by 28\% on source views and 25\% on novel views, LPIPS drops by 24\%, and 3D CD drops by 15\%.

Figs.~\ref{fig:qual_nvs} and~\ref{fig:qual_pointcloud} visually confirm these comparisons.
With four input views, VGGT-$\Omega$~\cite{vggtomega} recovers only the observed surfaces and leaves unobserved regions empty, whereas our model reconstructs the complete object. Meanwhile, the generative method ReconViaGen~\cite{reconviagen} hallucinates details inconsistent with the input views—turning the letter ``D'' into an ``O'' on the toy block (Fig.~\ref{fig:qual_pointcloud}, row 3) and adding a second red dot to the wooden toy (Fig.~\ref{fig:qual_nvs}, row 1)—whereas our model preserves both faithfully.
Against RnG~\cite{rng}, which also predicts unobserved regions, our 24\% lower LPIPS translates into visibly sharper textures: RnG blurs both the smiling mouth on the wooden toy (Fig.~\ref{fig:qual_nvs}, row 1) and the letter ``M'' on top of the toy block (Fig.~\ref{fig:qual_pointcloud}, row 3), whereas our model preserves these fine details by predicting novel views in a pretrained image latent space.

Beyond the four-view evaluation above, our model accepts an arbitrary number of unposed input views at inference time and generalizes well across 1, 2, 4, and 8 views, consistently outperforming RnG~\cite{rng}.
Detailed quantitative and qualitative comparisons across view counts are provided in Appendix~\ref{sec:supp_num_views}.

\subsection{Ablation Study}
\label{sec:ablation}
We ablate each design choice of Sec.~\ref{sec:latent} on GSO in Tab.~\ref{tab:ablation_study}.
Starting from a minimal baseline where both the depth and RGB heads use a simple MLP, each group varies one component while keeping the best setting from the preceding groups, with all models trained for 15K steps due to compute constraints.

\begin{table}[t]
\centering
\caption{\textbf{Ablation study.} For each ablation, only the indicated component is varied; remaining components use the best configuration from the preceding ablation groups. \textbf{Bold} marks the best metric within each group.}
\vspace{-0.1in}
\label{tab:ablation_study}
\setlength{\tabcolsep}{5pt}
\setlength{\aboverulesep}{0pt}  
\setlength{\belowrulesep}{0pt}
\renewcommand{\arraystretch}{1.2}
\resizebox{0.56\linewidth}{!}{%
\begin{tabular}{l l|c|c|c}
\toprule
 & & \textbf{Source View} & \multicolumn{2}{c}{\textbf{Novel View}} \\
\textbf{Ablation} & \textbf{Variant} & \textbf{Pose} & \textbf{Depth} & \textbf{Synthesis} \\
 & & AUC@30$\uparrow$ & Rel$\downarrow$ & LPIPS$\downarrow$ \\
\midrule
\multirow{2}{*}{\textit{RGB head}}
  & MLP & 89.0 & 1.30 & 0.165 \\
  & RAE decoder       & \textbf{89.7} & \textbf{1.08} & \textbf{0.117} \\
\midrule
\multirow{3}{*}{\textit{Supervision space}}
  & Latent only    & 88.2 & 1.49 & 0.179 \\
  & Latent + image & 86.8 & 1.53 & 0.127 \\
  & Image only     & \textbf{89.7} & \textbf{1.08} & \textbf{0.117} \\
\midrule
\multirow{2}{*}{\textit{Depth head}}
  & MLP & \textbf{89.7} & 1.08 & 0.117 \\
  & DPT decoder       & 88.2 & \textbf{0.76} & \textbf{0.115} \\
\midrule
\multirow{2}{*}[-0.9pt]{{\renewcommand{\arraystretch}{1.0}%
  \begin{tabular}[c]{@{}l@{}}\textit{Two-level}\\\textit{supervision}\end{tabular}}}
  & $\mathcal{L}_{\mathrm{img}}$ & 88.2 & 0.76 & 0.115 \\
  & $\mathcal{L}_{\mathrm{img}} + \mathcal{L}_{\mathrm{align}}$  & \textbf{89.5} & \textbf{0.73} & \textbf{0.112} \\
\midrule
\multirow{2}{*}{\textit{vs.\ Baseline}}
  & Ours (full)    & \textbf{89.5} & \textbf{0.73} & \textbf{0.112} \\
  & RnG (baseline) & 85.4 & 0.77 & 0.141 \\
\bottomrule
\end{tabular}%
}
\vspace{-0.2in}
\end{table}

\noindent\textbf{RGB head.}
Replacing the pixel-space MLP with the frozen RAE decoder (Eq.~\eqref{eq:latent}) substantially improves novel view synthesis and also benefits pose and depth estimation, confirming that pretrained 2D appearance priors overcome the bottleneck of learning texture synthesis from scratch.

\noindent\textbf{Supervision space.}
Given the RAE decoder, supervising the latent alone (\textit{Latent only}) or jointly with the image (\textit{Latent + image}) degrades all three tasks compared to supervising only the decoded image (\textit{Image only}), validating that latent-space supervision conflicts with the image-space geometric losses shared on the same backbone.

\noindent\textbf{Depth head.}
Upgrading the depth head from an MLP to a DPT decoder~\cite{dpt} markedly lowers depth error and further improves view synthesis, indicating that dense geometry prediction still requires a multi-scale decoding head.

\noindent\textbf{Two-level supervision.}
We next compare using only the image loss $\mathcal{L}_{\mathrm{img}}$ against our two-level supervision $\mathcal{L}_{\mathrm{img}} + \mathcal{L}_{\mathrm{align}}$ that adds the representation alignment loss (Eq.~\eqref{eq:align}).
Adding $\mathcal{L}_{\mathrm{align}}$ consistently improves pose, depth, and novel view synthesis, confirming that supervising intermediate backbone features provides a direct training signal that $\mathcal{L}_{\mathrm{img}}$ alone cannot provide.

\noindent\textbf{Comparison with baseline.}
Finally, we compare against the RnG baseline~\cite{rng} under the same
training budget and setup (\textit{vs.\ Baseline}).
Our full model changes only how novel-view appearance is predicted and
supervised, yet improves all three tasks consistently.
This gain is likely because rendering sharp textures requires locating
each surface point accurately in the source views—the same correspondence
that pose and depth estimation rely on—showing that the three tasks are
complementary in a unified network.
\section{Analysis of Equivalent-Sample Law}
\label{sec:scaling}
\subsection{Experimental Setting}
\label{sec:exp_setting}

\noindent\textbf{Training trajectories and fitting.}
We train models across different batch sizes $B$ and training steps $S$.
At a constant learning rate, five training trajectories with $B \in \{16, 32, 64, 96, 192\}$ yield 99 checkpoints spanning 0.19M--7.68M total training samples, and nine cooldown branches are launched from these trajectories at different batch sizes and steps.
All runs use 448$\times$448 for input and evaluation, unlike the 256$\times$256 setting of Tab.~\ref{tab:main_comparison}. Sec.~\ref{sec:exp_transfer} shows that the fitted law transfers to that setting.
For a fair comparison, all methods are fitted on the same data in the same way~\cite{schaipp2026}, as detailed in Appendix~\ref{sec:supp_fit}.

\begin{table}[t]
\centering
\caption{\textbf{Constant-learning-rate prediction.} We report the mean absolute relative error (\%; lower is better).}
\vspace{-0.1in}
\setlength{\tabcolsep}{5.5pt}
\setlength{\aboverulesep}{0pt}  
\setlength{\belowrulesep}{0pt}
\renewcommand{\arraystretch}{1.15}
\resizebox{0.56\linewidth}{!}{%
\begin{tabular}{l c|c|c|c}
\toprule
\multirow{2}{*}{\textbf{Setting}} & \multirow{2}{*}{\textbf{Method}} & \textbf{Source View} & \multicolumn{2}{c}{\textbf{Novel View}} \\
 & & \textbf{Pose} & \textbf{Depth} & \textbf{Synthesis} \\
\midrule
 \multirow{2}{*}{\textit{Interpolation}}
 & Three-term law~\cite{schaipp2026} & 1.24 & 2.53 & 1.39 \\
 & Ours & \textbf{1.21} & \textbf{2.03} & \textbf{0.74} \\
\midrule
 \multirow{2}{*}{\textit{Extrapolation}}
 & Three-term law~\cite{schaipp2026} & 1.64 & 2.47 & 2.49 \\
 & Ours & \textbf{1.44} & \textbf{1.96} & \textbf{1.12} \\
\midrule
 \multirow{2}{*}{\textit{Cross-batch}}
 & Three-term law~\cite{schaipp2026} & 1.69 & 5.69 & 3.81 \\
 & Ours & \textbf{1.22} & \textbf{2.42} & \textbf{0.96} \\
\bottomrule
\end{tabular}%
}
\label{tab:additive}
\vspace{-0.1in}
\end{table}

\noindent\textbf{Evaluation.}
We report the mean absolute relative error (\%) of predicted pose (AUC@30), novel-view depth (Rel), and novel view synthesis (LPIPS) on GSO, \ie, the absolute difference between the predicted and measured values divided by the measured value.
At a constant learning rate, we evaluate three settings:
1) \textit{Interpolation} fits and evaluates within 3.2M samples by five-fold cross-validation.
2) \textit{Extrapolation} fits up to 3.2M samples and evaluates from 3.2M to 7.68M samples (2.4$\times$ the fitted budget).
3) \textit{Cross-batch} fits four batch sizes within 3.2M samples and evaluates the fifth in turn.
For the cooldown, we keep the constant-learning-rate law fitted up to 3.2M samples and fit only the cooldown term on five cooldown runs up to 2.56M samples, then evaluate on the other four (2.56M--7.68M samples, up to 3$\times$ the fitted budget).

\begin{figure*}[t]
  \centering
  \includegraphics[width=\textwidth]{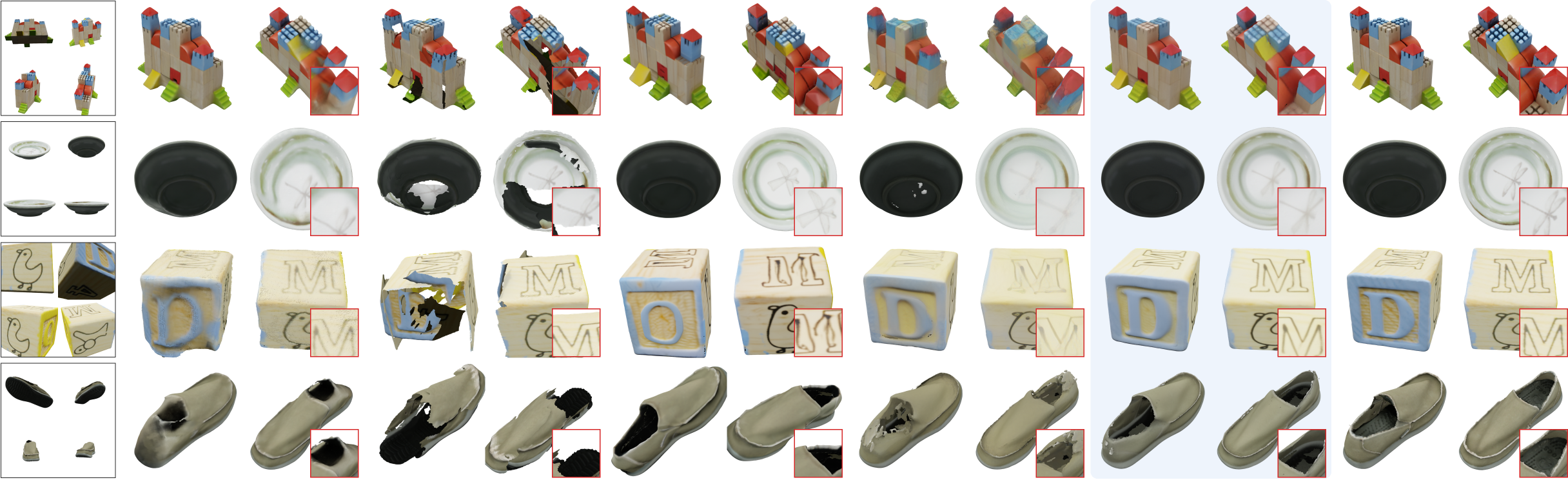}\\[2pt]
    {\small%
  \makebox[\textwidth][l]{%
    \hspace{0.03701\textwidth}\makebox[0pt][c]{Input}%
    \hspace{0.11801\textwidth}\makebox[0pt][c]{LSRM~\cite{lsrm}}%
    \hspace{0.15419\textwidth}\makebox[0pt][c]{VGGT-$\Omega$~\cite{vggtomega}}%
    \hspace{0.15419\textwidth}\makebox[0pt][c]{ReconViaGen~\cite{reconviagen}}%
    \hspace{0.15420\textwidth}\makebox[0pt][c]{RnG~\cite{rng}}%
    \hspace{0.15419\textwidth}\makebox[0pt][c]{\textbf{Ours}}%
    \hspace{0.15420\textwidth}\makebox[0pt][c]{GT}%
  }}
 \vspace{-0.2in}
  \caption{Visual comparisons of reconstructed 3D objects between our method and previous approaches.}
  \label{fig:qual_pointcloud}
 \vspace{-0.1in}
\end{figure*}

\subsection{Comparison with Existing Scaling Laws}
\label{sec:exp_constant}
\noindent\textbf{Constant-learning-rate prediction.}
Tab.~\ref{tab:additive} compares our constant-learning-rate law in Eq.~\eqref{eq:law} with the three-term law~\cite{schaipp2026}.
Our law achieves lower prediction error across all three tasks and all three settings, even though it shares a single pair $(b_0, \kappa)$ across tasks to convert total training samples into equivalent samples and fits only three task-specific parameters $(E_k, C_k, \gamma_k)$ per task instead of five.
In \textit{Extrapolation}, our law predicts trajectories up to $2.4\times$ the fitted budget within 2\% error on every task.
The improvement is largest in \textit{Cross-batch}, where the error drops from 5.69\% to 2.42\% on depth and from 3.81\% to 0.96\% on novel view synthesis.
This result confirms that all three tasks follow the same equivalent samples $D_{\mathrm{eq}}$, enabling the law to generalize accurately to unseen batch sizes.

\begin{table}[t!]
\centering
\caption{\textbf{Cooldown prediction.} We report the mean absolute relative error (\%; lower is better).}
\vspace{-0.1in}
\setlength{\tabcolsep}{4pt}
\setlength{\aboverulesep}{0pt}  
\setlength{\belowrulesep}{0pt}
\renewcommand{\arraystretch}{1.15}
\resizebox{0.56\linewidth}{!}{%
\begin{tabular}{c c|c|c|c}
\toprule
\multirow{2}{*}{\textbf{Constant-LR law}} & \multirow{2}{*}{\textbf{Cooldown term}} & \textbf{Source View} & \multicolumn{2}{c}{\textbf{Novel View}} \\
 & & \textbf{Pose} & \textbf{Depth} & \textbf{Synthesis} \\
\midrule
 Three-term law~\cite{schaipp2026} & Qiu et al.~\cite{qiu2025scaling} & 0.37 & 4.51 & 3.21 \\
\midrule
 Ours & Qiu et al.~\cite{qiu2025scaling} & 0.77 & 2.80 & \textbf{0.21} \\
 Ours & von R\"utte et al.~\cite{vonrutte2026scaling} & 0.54 & 3.60 & 1.01 \\
 Ours & Ours & \textbf{0.29} & \textbf{2.60} & 0.28 \\
\bottomrule
\end{tabular}%
}
\label{tab:cooldown}
\vspace{-0.1in}
\end{table}

\noindent\textbf{Cooldown prediction.}
Tab.~\ref{tab:cooldown} further evaluates post-cooldown prediction along two axes.
First, fixing the constant-learning-rate law to Eq.~\eqref{eq:law} and varying only the cooldown term among Qiu et al.~\cite{qiu2025scaling}, von R\"utte et al.~\cite{vonrutte2026scaling}, and Eq.~\eqref{eq:cool} (last three rows), our cooldown term yields the lowest error on pose and depth and competitive accuracy on novel view synthesis. Second, against the literature baseline combining the three-term law~\cite{schaipp2026} with Qiu et al.\ (first row), our full law (last row) lowers the error from 0.37\% to 0.29\% on pose, 4.51\% to 2.60\% on depth, and 3.21\% to 0.28\% on novel view synthesis.
Consequently, the final performance after cooldown can be predicted within 2.6\% error at up to $3\times$ the fitted budget, allowing the training budget and batch size to be planned in advance.

\subsection{Transfer to New Resolution or Training Data}
\label{sec:exp_transfer}
In practice, the training setting of a model often changes, \eg, a new input resolution or new training data, and refitting the law from a new sweep over batch sizes and steps after each change would be costly.
Our model in Tab.~\ref{tab:main_comparison} is one such case: it is trained and evaluated at 256$\times$256, whereas the law is fitted at 448$\times$448 (Sec.~\ref{sec:exp_setting}).
We therefore test whether the fitted law transfers to a new resolution or even new data by two trajectories:
the experiment above on the same training data (\textit{New resolution}), and another at the same resolution on 108K objects that differ in both rendering and data distribution (\textit{New resolution \& data}; see Appendix~\ref{sec:supp_data} for details).

We find that these changes mainly shift the irreducible error $E_k$ and coefficient $C_k$, whereas the equivalent-sample parameters $(b_0, \kappa)$ and power-law exponent $\gamma_k$—which govern how the error decreases with training—can be reused directly from the source data.
In Tab.~\ref{tab:transfer}, we therefore fix $(b_0, \kappa)$ and $\gamma_k$ from the source data, refit only $E_k$ and $C_k$ on each new trajectory up to 38K steps, and predict all later checkpoints up to 96K steps ($2.5\times$ the fitted budget, matching \textit{Extrapolation} in Tab.~\ref{tab:additive}).
In both settings, the resulting errors are close to those on the source data, confirming that adapting the law to a new resolution or dataset requires only a single short trajectory.

\begin{table}[t]
\centering
\caption{\textbf{Transfer to new resolution \& training data.} We report the mean absolute relative error (\%; lower is better).}
\vspace{-0.1in}
\setlength{\tabcolsep}{3.0pt}
\setlength{\aboverulesep}{0pt}  
\setlength{\belowrulesep}{0pt}
\renewcommand{\arraystretch}{1.15}
\resizebox{0.6\linewidth}{!}{%
\begin{tabular}{l c|c|c|c}
\toprule
\multirow{2}{*}{\textbf{Law fitted $\rightarrow$ applied}} & \textbf{Fitted on} & \textbf{Source View} & \multicolumn{2}{c}{\textbf{Novel View}} \\
 & \textbf{this data} & \textbf{Pose} & \textbf{Depth} & \textbf{Synthesis} \\
\midrule
 \textit{Source $\rightarrow$ Source} & all & 1.44 & 1.96 & 1.12 \\
\midrule
 \textit{Source $\rightarrow$ New resolution} & $E_k, C_k$ & 1.68 & 1.20 & 0.90 \\
 \textit{Source $\rightarrow$ New resolution \& data} & $E_k, C_k$ & 1.84 & 2.04 & 1.93 \\
\bottomrule
\end{tabular}%
}
\label{tab:transfer}
\vspace{-0.1in}
\end{table}

\subsection{Using the Equivalent-Sample Law}
\label{sec:exp_use}
Based on the experiments above, we obtain our final Equivalent-Sample Law after the cooldown:
\begingroup\addtolength{\abovedisplayskip}{-0.05in}%
\addtolength{\belowdisplayskip}{-0.05in}
\begin{equation}
\begin{aligned}
t^{\mathrm{cool}}_{\mathrm{NVS}}   &= 0.0599  + 0.0707\,(D_{\mathrm{eq}}/D_0)^{-0.278},\\
t^{\mathrm{cool}}_{\mathrm{depth}} &= 0.142 + 0.662\,(D_{\mathrm{eq}}/D_0)^{-0.196},\\
t^{\mathrm{cool}}_{\mathrm{pose}}  &= 10.9\,(D_{\mathrm{eq}}/D_0)^{-0.206},
\end{aligned}
\label{eq:fitted_cool}
\end{equation}
in which
\begin{equation}
D_{\mathrm{eq}} = \frac{BS}{1 + B/B_{\mathrm{crit}}}, \qquad B_{\mathrm{crit}} = 57.1\,(D_{\mathrm{eq}}/D_0)^{0.737},
\label{eq:fitted_deq}
\end{equation}
\endgroup
with $D_0 = 0.32$M samples. Here $t^{\mathrm{cool}}$ denotes LPIPS, Rel, and $100 - \mathrm{AUC@30}$ for the three tasks. The exponents imply that doubling the equivalent samples removes 18\%, 13\%, and 13\% of the reducible error of novel view synthesis, depth, and pose. The critical batch size $B_{\mathrm{crit}}$ grows from 57 at 0.32M to 312 at 3.2M equivalent samples, so larger budgets can afford larger batches.

In practice, the law serves three purposes:
\begin{itemize}
\item \textbf{Predicting future performance.}
The law extrapolates well beyond the data it is fitted on: even on new training data, it needs only the early part of a single trajectory to predict performance when trained up to $2.5\times$ longer, within 2.1\% error (Tab.~\ref{tab:transfer}).
This accuracy allows practitioners to determine early in training whether a trajectory will reach its target, so that unpromising trajectories can be stopped before they consume their full budget.
\item \textbf{Choosing the training recipe.}
At a fixed training budget, batch size governs the trade-off between training speed and accuracy: a larger batch finishes in fewer steps across more GPUs, but wastes more samples and ends at a higher error.
Our law quantifies this trade-off and reveals that the error cost of large batches decreases as the budget grows: $B=192$ trains $6\times$ faster than $B=32$ across $6\times$ as many GPUs, incurring 7.2\% higher post-cooldown LPIPS at 3.2M samples but only 2.8\% at 7.68M samples.
Practitioners can thus select the batch size before training to meet a wall-clock budget at a known accuracy cost.
\item \textbf{Determining the required dataset size.}
Given a target sample budget $D = B S$, the dataset-size bound in Eq.~\eqref{eq:unique_objects} tells practitioners how many unique 3D objects are needed ($P_{\max} = 150$ for negligible degradation, or $P_{\max} = 400$ for $2.7\times$ fewer objects at a mild accuracy cost).
For example, our final model ($D = 7.62$M samples) requires at least 51K unique objects for negligible degradation or 19K for mild degradation, so our 113.5K-object dataset (67 passes) operates well within the negligible-degradation regime.
Before large-scale training, this bound guides how many unique 3D objects to prepare without unnecessary data collection or accuracy loss from excessive repetition.
\end{itemize}

\section{Conclusion}
In this paper, we present CountRnG to make every training sample count in unified 3D reconstruction in two ways.
First, we formulate novel view rendering in a pretrained latent space, freeing the network from learning texture from scratch so that each sample contributes more.
Second, our Equivalent-Sample Law disentangles batch size from training steps via shared equivalent samples, quantifying sample waste and predicting final accuracy before training.
Combining both designs, CountRnG achieves state-of-the-art accuracy over both unified and specialized methods.

{
    \small
    \bibliographystyle{ieeenat_fullname}
    \bibliography{main}
}

\appendixpage
\suppressfloats[t]
\appendix
This supplementary document highlights two main additions to the main
paper: (1)~evaluations on real-world benchmarks (uCO3D and CO3D-v2) and
in-the-wild data that verify the generalization ability of CountRnG in
real-world scenarios (Sec.~\ref{sec:supp_real_data}) and (2)~a controlled
analysis explaining why our Equivalent-Sample Law tolerates multi-pass
data repetition through multi-view combination diversity
(Sec.~\ref{sec:supp_data_repetition}).
We also include additional results on GSO, limitations, complete fitted
laws, and experimental details
(Secs.~\ref{sec:supp_num_views}--\ref{sec:supp_eval}).
We recommend visiting our \href{https://countrng.github.io/}{project page}
for video visualizations of our 3D reconstruction and view synthesis
results.

\section{Evaluation on Real-World Datasets}
\label{sec:supp_real_data}
In this section, we conduct experiments on real-world datasets to further validate the effectiveness and
generalization ability of CountRnG in real-world scenarios.
We first introduce the datasets and evaluation protocol
(Sec.~\ref{sec:supp_real_setup}), and then present comparisons with
existing methods on uCO3D~\cite{uco3d}, CO3D-v2~\cite{co3d}, and our
in-the-wild captures.

\subsection{Experimental Details}
\label{sec:supp_real_setup}
\paragraph{Training and evaluation datasets.}
We train our model in two stages: synthetic pre-training followed by
real-world fine-tuning.
In the first stage, we use the 96K-step constant-learning-rate model from
the \textit{New resolution \& data} transfer experiment (Sec.~\ref{sec:exp_transfer} of the
main paper), whose synthetic training data are rendered to more closely
reflect real-world captures (detailed in Sec.~\ref{sec:supp_data}).
In the second stage, we fine-tune this model on 12,731 real-world object
videos from uCO3D~\cite{uco3d} for 60K steps at $B = 32$, with a peak
learning rate of $1.06\times10^{-4}$ and a 12K-step cooldown via
Eq.~\eqref{eq:supp_cooldown}.
Each training sample draws 4 unposed source views and 3 target views from
a video sequence at $256\times256$ resolution.
We evaluate on three real-world test sets: (1)~1,000 held-out sequences
from uCO3D~\cite{uco3d} (covering 342 categories) that are excluded from
training, (2)~997 sequences from CO3D-v2~\cite{co3d} across 51
categories for unseen cross-dataset evaluation (with 4 unposed source
views and 10 target views per sequence in both benchmarks), and
(3)~in-the-wild object images captured with an iPhone~17 to further test
generalization to casual handheld captures.

\paragraph{Evaluation details.}
All methods are evaluated at $256\times256$ resolution in the unposed
setting from 4 source images.
Because RnG~\cite{rng} and ReconViaGen~\cite{reconviagen} operate on
segmented objects with white backgrounds, we provide foreground masks for
their inputs and compute all novel view synthesis and depth metrics
within the foreground object masks across all methods.
Complete 3D Chamfer Distance is omitted because the reference depth
annotations on real-world videos are sparse and incomplete.
By default, all methods are evaluated directly without scale alignment.
For VGGT-$\Omega$~\cite{vggtomega}, we observe that its predicted depth
recovers accurate geometry shapes but has a global scale offset from the
reference depth; we therefore additionally report a scale-aligned version
using the ground-truth source-camera distances.

\subsection{Comparison on uCO3D and CO3D-v2}
\label{sec:supp_real_quant}

Table~\ref{tab:supp_real_quant} presents quantitative comparisons on
uCO3D~\cite{uco3d} and CO3D-v2~\cite{co3d}.
Note that the released RnG~\cite{rng} and ReconViaGen~\cite{reconviagen}
models are trained on synthetic objects with clean backgrounds; as a
result, they struggle to estimate camera poses under real-world camera
distributions (reaching only 1.38--2.31 in pose AUC@30 for RnG and
27.21--29.94 for ReconViaGen).
Because target-view rendering relies on the estimated source-view poses
to place the object in the camera frame, these pose errors cause the
synthesized objects to be misaligned with the ground truth in pixel
space, leading to large depth errors and low novel view synthesis scores.

Compared with the real-world-trained specialists
VGGT-$\Omega$~\cite{vggtomega} and LagerNVS~\cite{lagernvs}, CountRnG
jointly recovers accurate camera poses, depth, and novel views in a
single unified model, matching or surpassing each specialist on its
dedicated tasks while using far less real-world training data.
Specifically, VGGT-$\Omega$~\cite{vggtomega} predicts only source-view
poses and depth (without novel-view generation) and is trained on a large
collection of real-world datasets that includes both uCO3D and CO3D-v2.
Even though our model is fine-tuned only on uCO3D and doesn't see CO3D-v2
during training, CountRnG outperforms VGGT-$\Omega$ in pose AUC@30 on
both uCO3D (95.26 vs.\ 93.33) and unseen CO3D-v2 (91.52 vs.\ 91.06),
and achieves much lower source-view depth Rel (1.567 vs.\ 2.968 and 4.393
vs.\ 6.200) even after VGGT-$\Omega$ is scale-aligned with ground-truth
camera distances.
Similarly, although LagerNVS~\cite{lagernvs} is trained on uCO3D and
additional real-world datasets specifically for view synthesis, CountRnG
achieves comparable LPIPS on both uCO3D (0.0840 vs.\ 0.0816) and
unseen CO3D-v2 (0.1048 vs.\ 0.1021) while additionally recovering
camera poses and 3D geometry that LagerNVS cannot estimate.

\begin{figure*}[t]
  \centering
  \includegraphics[width=\textwidth]{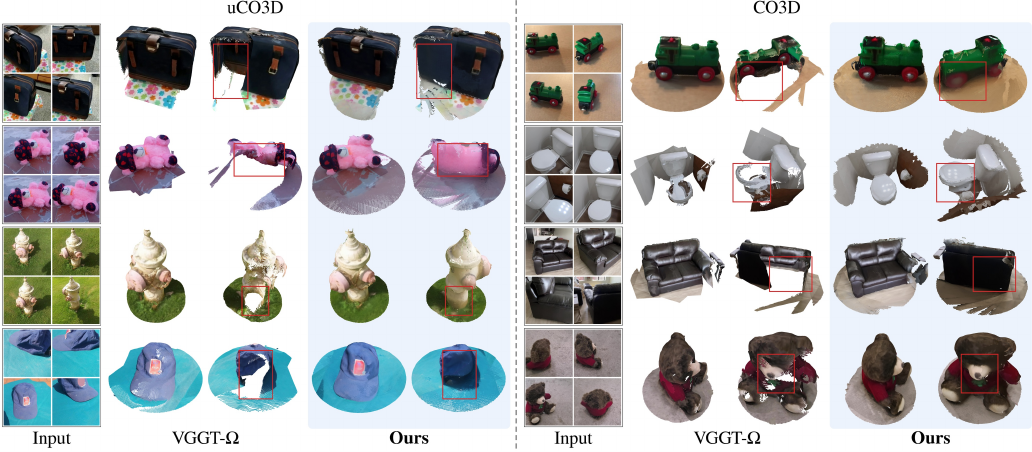}
  \caption{\textbf{Qualitative comparison of 3D reconstruction on
    uCO3D~\cite{uco3d} and CO3D-v2~\cite{co3d}.} From 4 unposed input
    views (\textit{Input}), we render the 3D reconstructions of
    VGGT-$\Omega$~\cite{vggtomega} and CountRnG (\textbf{Ours}) from two
    viewpoints for each scene. Red boxes highlight regions that are not
    directly observed in the input views, where VGGT-$\Omega$ leaves
    large holes while our model recovers complete 3D geometry.}
  \label{fig:supp_real_qual}
\end{figure*}

Figure~\ref{fig:supp_real_qual} visually illustrates this comparison in
3D reconstruction on uCO3D and CO3D-v2 from 4 unposed input views, where
each scene is rendered from two viewpoints.
Because VGGT-$\Omega$~\cite{vggtomega} predicts geometry only for the
input views, it recovers the surfaces visible in the four input images
but leaves large missing regions on self-occluded or unobserved sides
(highlighted by the red boxes), such as the hollow back of the blue cap
on uCO3D (left, row~4) and the missing back panel of the sofa on CO3D-v2
(right, row~3).
In contrast, by unifying geometry estimation with novel view synthesis,
CountRnG queries novel viewpoints around the scene to complete these
unobserved regions, producing complete and coherent 3D reconstructions on
both uCO3D and unseen CO3D-v2.

\begin{table*}[t]
\centering
\caption{\textbf{Quantitative comparison on real-world datasets.} We
evaluate all methods on held-out uCO3D~\cite{uco3d} sequences and unseen
CO3D-v2~\cite{co3d} sequences at $256\times256$ resolution from 4 unposed
input views. `—' indicates that the method is not capable of delivering
that output. \textit{VGGT-$\Omega$ (aligned)} denotes
VGGT-$\Omega$~\cite{vggtomega} after rescaling its predicted depth using
the ground-truth source-camera distances. \textbf{Bold} and
\textcolor{blue}{blue} indicate the best and second-best results.}
\label{tab:supp_real_quant}
\setlength{\tabcolsep}{5pt}
\setlength{\aboverulesep}{0pt}
\setlength{\belowrulesep}{0pt}
\renewcommand{\arraystretch}{1.18}
\newcommand{\z}{\phantom{0}}
\newcommand{\second}[1]{\textcolor{blue}{#1}}
\resizebox{0.93\textwidth}{!}{%
\begin{tabular}{c l|ccc|cc|cc|ccc}
\toprule
\multirow{3}{*}{\textbf{Dataset}} &
\multirow{3}{*}{\textbf{Method}} &
\multicolumn{5}{c|}{\textit{Reconstruction}} &
\multicolumn{5}{c}{\textit{Generation}} \\
 & & \multicolumn{3}{c|}{Pose} &
\multicolumn{2}{c|}{Source View Depth} &
\multicolumn{2}{c|}{Novel View Depth} &
\multicolumn{3}{c}{Novel View Synthesis} \\
 & & RA@5$\uparrow$ & RT@5$\uparrow$ & AUC@30$\uparrow$ &
Rel$\downarrow$ & a1$\uparrow$ &
Rel$\downarrow$ & a1$\uparrow$ &
PSNR$\uparrow$ & SSIM$\uparrow$ & LPIPS$\downarrow$ \\
\midrule
\multirow{6}{*}{uCO3D~\cite{uco3d}}
 & VGGT-$\Omega$~\cite{vggtomega} &
   \textbf{96.80} & \second{95.70} & \second{93.33} &
   \z9.103 & 92.85 & — & — & — & — & — \\
 & VGGT-$\Omega$~\cite{vggtomega} (aligned) &
   \textbf{96.80} & \second{95.70} & \second{93.33} &
   \z\second{2.968} & \textbf{99.14} & — & — & — & — & — \\
 & LagerNVS~\cite{lagernvs} &
   — & — & — & — & — & — & — &
   \textbf{20.241} & \textbf{0.907} & \textbf{0.0816} \\
 & ReconViaGen~\cite{reconviagen} &
   \z4.40 & \z8.30 & 27.21 & 45.054 & 60.86 & 46.679 & 58.19 &
   \z9.389 & 0.820 & 0.1766 \\
 & RnG~\cite{rng} &
   \z0.00 & \z0.00 & \z1.38 & \z9.176 & 92.06 &
   \z\second{9.526} & \second{91.22} &
   \z9.329 & 0.831 & 0.1885 \\
 & CountRnG (\textbf{Ours}) &
   \textbf{96.80} & \textbf{96.70} & \textbf{95.26} &
   \z\textbf{1.567} & \second{99.03} &
   \z\textbf{2.539} & \textbf{98.21} &
   \second{19.586} & \second{0.901} & \second{0.0840} \\
\midrule
\multirow{6}{*}{CO3D-v2~\cite{co3d}}
 & VGGT-$\Omega$~\cite{vggtomega} &
   \textbf{95.29} & \textbf{89.37} & \second{91.06} &
   19.266 & 62.24 & — & — & — & — & — \\
 & VGGT-$\Omega$~\cite{vggtomega} (aligned) &
   \textbf{95.29} & \textbf{89.37} & \second{91.06} &
   \z\second{6.200} & \textbf{97.87} & — & — & — & — & — \\
 & LagerNVS~\cite{lagernvs} &
   — & — & — & — & — & — & — &
   \textbf{19.842} & \textbf{0.890} & \textbf{0.1021} \\
 & ReconViaGen~\cite{reconviagen} &
   \z5.82 & \z9.53 & 29.94 & 41.735 & 58.12 & 43.668 & 56.17 &
   \z9.161 & 0.803 & 0.1979 \\
 & RnG~\cite{rng} &
   \z0.10 & \z0.20 & \z2.31 & 11.489 & 88.64 &
   \second{12.270} & \second{87.30} &
   \z9.669 & 0.818 & 0.2063 \\
 & CountRnG (\textbf{Ours}) &
   \second{93.88} & \second{88.97} & \textbf{91.52} &
   \z\textbf{4.393} & \second{95.96} &
   \z\textbf{6.402} & \textbf{93.78} &
   \second{18.940} & \second{0.884} & \second{0.1048} \\
\bottomrule
\end{tabular}%
}
\end{table*}

\begin{figure*}[t]
  \centering
  \includegraphics[width=\textwidth]{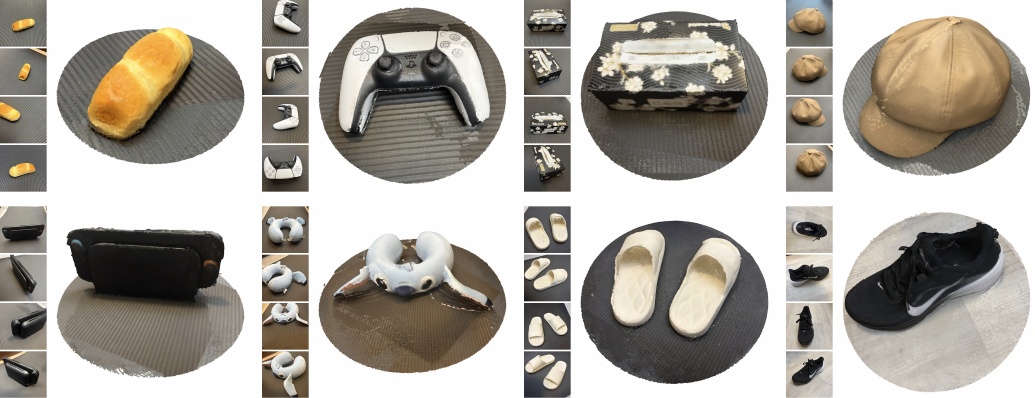}
  \caption{\textbf{3D reconstruction on in-the-wild scenes.}
    For each scene, the left column shows the 4 unposed input images
    captured with a handheld iPhone~17, and the right shows the complete
    3D reconstruction produced by CountRnG.}
  \label{fig:supp_inthewild}
\end{figure*}

\subsection{Generalization to In-the-Wild Captures}
\label{sec:supp_inthewild}

Beyond the uCO3D and CO3D-v2 benchmarks, we further test the
generalization ability of CountRnG in the wild on casual handheld images
captured with an iPhone~17 (Fig.~\ref{fig:supp_inthewild}).
Given only 4 unposed images without camera calibration or foreground
masks, our model reconstructs complete and clean 3D scenes across diverse
everyday objects, materials, and layouts.
In particular, CountRnG faithfully recovers fine geometric structures
(\eg, the buttons and grips of the game controller) and sharp surface
textures (\eg, the floral pattern on the tissue box) together with the
supporting tabletop surface, demonstrating strong generalization to
casual real-world captures.

\section{Mechanism of Data Repetition Tolerance}
\label{sec:supp_data_repetition}

In Sec.~\ref{sec:law} of the main paper, we show that our Equivalent-Sample Law holds under multi-pass object repetition—up to 150 passes with negligible degradation and 400 passes with mild degradation—far exceeding the roughly 4-epoch limit of LLM pre-training~\cite{muennighoff2023scaling}.
We hypothesize that this two-order-of-magnitude difference comes from the diversity of multi-view combinations sampled from each object.
Specifically, each time an object is sampled during training, we randomly select 4 source views and 3 target views from its 25--40 rendered views, yielding about $7\times10^{8}$ possible view combinations for a 25-view object.
Because of this combinatorial view space, even when the same 3D objects repeat across passes, the training view combinations rarely repeat.

\begin{table*}[t]
\centering
\caption{\textbf{Effect of view-combination diversity under object
repetition.} All models are trained for 88K steps at $B = 16$ and
evaluated on GSO at $448\times448$ resolution (12.4 passes per object on
100\% data and 124 passes on 10\% data). Numbers in parentheses denote
relative changes compared with the first row.}
\label{tab:supp_view_comb}
\setlength{\tabcolsep}{4.5pt}
\setlength{\aboverulesep}{0pt}
\setlength{\belowrulesep}{0pt}
\renewcommand{\arraystretch}{1.18}
\newcommand{\pdiff}[1]{~{\scriptsize (#1)}}
\newcommand{\pref}{\phantom{~{\scriptsize ($+$0.0\%)}}}
\resizebox{\textwidth}{!}{%
\begin{tabular}{c l|ccc|cc|ccc}
\toprule
\multirow{2}{*}{\textbf{Objects}} &
\multirow{2}{*}{\textbf{View Sampling}} &
\multicolumn{3}{c|}{\textbf{Source View Pose}} &
\multicolumn{2}{c|}{\textbf{Novel View Depth}} &
\multicolumn{3}{c}{\textbf{Novel View Synthesis}} \\
 & &
RA@5$\uparrow$ & RT@5$\uparrow$ & AUC@30$\uparrow$ &
Rel$\downarrow$ & a1$\uparrow$ &
PSNR$\uparrow$ & SSIM$\uparrow$ & LPIPS$\downarrow$ \\
\midrule
100\% & Random &
  83.69\pref & 82.23\pref & 83.74\pref &
  0.864\pref & 99.79\pref &
  24.50\pref & 0.883\pref & 0.1185\pref \\
\midrule
\multirow{3}{*}{10\%} & Random &
  82.14\pdiff{$-$1.9\%} & 83.30\pdiff{$+$1.3\%} & 83.18\pdiff{$-$0.7\%} &
  0.858\pdiff{$-$0.7\%} & 99.77\pdiff{0.0\%} &
  24.51\pdiff{0.0\%} & 0.883\pdiff{0.0\%} & 0.1172\pdiff{$-$1.0\%} \\
 & 6 fixed combinations &
  84.66\pdiff{$+$1.2\%} & 84.66\pdiff{$+$3.0\%} & 84.97\pdiff{$+$1.5\%} &
  0.870\pdiff{$+$0.6\%} & 99.76\pdiff{0.0\%} &
  24.48\pdiff{$-$0.1\%} & 0.883\pdiff{0.0\%} & 0.1166\pdiff{$-$1.6\%} \\
 & 1 fixed combination &
  78.93\pdiff{$-$5.7\%} & 77.48\pdiff{$-$5.8\%} & 78.98\pdiff{$-$5.7\%} &
  0.999\pdiff{$+$15.5\%} & 99.67\pdiff{$-$0.1\%} &
  23.88\pdiff{$-$2.6\%} & 0.877\pdiff{$-$0.6\%} & 0.1237\pdiff{$+$4.4\%} \\
\bottomrule
\end{tabular}%
}
\end{table*}

To test this hypothesis, we follow the $B = 16$, $448\times448$ constant-learning-rate setup of Sec.~\ref{sec:exp_setting} and train on the 10\% object subset ($U = 11{,}353$) for 88K steps (124 passes per object) while restricting each object to 6 or 1 fixed view combinations instead of random view sampling (Tab.~\ref{tab:supp_view_comb}).
Even with only 6 fixed view combinations per object, every metric remains on par with random view sampling on 100\% of the objects (12.4 passes per object).
In contrast, restricting each object to a single fixed view combination degrades every metric relative to the 100\% baseline, lowering pose AUC@30 by 5.7\% (78.98 vs.\ 83.74), raising novel-view depth Rel by 15.5\% (0.999 vs.\ 0.864), and raising LPIPS by 4.4\% (0.1237 vs.\ 0.1185).
This controlled comparison confirms that multi-view combination diversity keeps repeated 3D objects effective across passes and accounts for why 3D reconstruction tolerates far more passes than LLM pre-training.

\section{More Experimental Results}
\subsection{Different Numbers of Input Views}
\label{sec:supp_num_views}

\begin{table*}[t]
\centering
\caption{\textbf{Different numbers of input views.} We evaluate
RnG~\cite{rng} and CountRnG on the GSO dataset at 256$\times$256
resolution with 1, 2, 4, and 8 input views.}
\vspace{-0.1in}
\setlength{\tabcolsep}{4pt}
\resizebox{0.88\linewidth}{!}{
\begin{tabular}{ c  c | ccc | cc | cc | ccc | c} \toprule
 \multirow{3}{*}{\#Views} & &
   \multicolumn{5}{c|}{\textit{Reconstruction}} &
   \multicolumn{5}{c|}{\textit{Generation}} & \textit{Complete} \\
 & & \multicolumn{3}{c|}{Pose} &
   \multicolumn{2}{c|}{Source View Depth} &
   \multicolumn{2}{c|}{Novel View Depth} &
   \multicolumn{3}{c|}{Novel View Synthesis} &
   \textit{3D} \\
 & & RA@5$\uparrow$ & RT@5$\uparrow$ & AUC@30$\uparrow$ &
   Rel$\downarrow$ & a1$\uparrow$ & Rel$\downarrow$ & a1$\uparrow$ &
   PSNR$\uparrow$ & SSIM$\uparrow$ & LPIPS$\downarrow$ &
   CD$\downarrow$ \\
\midrule
 \multirow{2}{*}{1} & RnG~\cite{rng} &
   \multicolumn{3}{c|}{\multirow{2}{*}{\textit{not applicable}}} &
   3.326 & 99.161 & 3.443 & 98.122 &
   19.452 & 0.811 & 0.1821 & 0.0164 \\
 & CountRnG (\textbf{Ours}) & & & &
   \textbf{2.518} & \textbf{99.461} & \textbf{2.768} & \textbf{98.627} &
   \textbf{20.553} & \textbf{0.828} & \textbf{0.1638} &
   \textbf{0.0141} \\
\midrule
 \multirow{2}{*}{2} & RnG~\cite{rng} &
   82.427 & 87.573 & 85.162 &
   0.932 & 99.906 & 1.245 & 99.670 &
   23.400 & 0.860 & 0.1249 & 0.0088 \\
 & CountRnG (\textbf{Ours}) &
   \textbf{92.621} & \textbf{94.854} & \textbf{93.084} &
   \textbf{0.637} & \textbf{99.947} & \textbf{0.934} & \textbf{99.769} &
   \textbf{24.943} & \textbf{0.882} & \textbf{0.1042} &
   \textbf{0.0075} \\
\midrule
 \multirow{2}{*}{4} & RnG~\cite{rng} &
   85.146 & 86.019 & 86.942 &
   0.584 & 99.929 & 0.717 & 99.850 &
   26.276 & 0.891 & 0.0975 & 0.0067 \\
 & CountRnG (\textbf{Ours}) &
   \textbf{94.078} & \textbf{93.786} & \textbf{94.511} &
   \textbf{0.419} & \textbf{99.955} & \textbf{0.539} & \textbf{99.890} &
   \textbf{28.282} & \textbf{0.915} & \textbf{0.0740} &
   \textbf{0.0057} \\
\midrule
 \multirow{2}{*}{8} & RnG~\cite{rng} &
   85.340 & 86.505 & 87.369 &
   0.535 & 99.925 & 0.595 & 99.875 &
   27.614 & 0.902 & 0.0858 & 0.0060 \\
 & CountRnG (\textbf{Ours}) &
   \textbf{93.786} & \textbf{94.369} & \textbf{95.168} &
   \textbf{0.390} & \textbf{99.950} & \textbf{0.442} & \textbf{99.912} &
   \textbf{29.773} & \textbf{0.929} & \textbf{0.0602} &
   \textbf{0.0049} \\
\bottomrule
\end{tabular}
} 
\label{tab:num_input_views}
\vspace{-0.1in}
\end{table*}

Although CountRnG is trained only with 4 source views
(Sec.~\ref{sec:supp_data}), our attention-based architecture accepts an
arbitrary number of unposed input views at inference time and generalizes
well across different view counts.
To evaluate this generalization ability, we test our model on all 1,030
GSO objects at $256\times256$ resolution with 1, 2, 4, and 8 unposed
input views while keeping the 10 target views fixed
(Tab.~\ref{tab:num_input_views}).

Even from a single input view (where relative pose metrics are not
applicable), CountRnG produces reasonable geometry and appearance
($0.1638$ in $\mathrm{LPIPS}$ and $0.0141$ in $\mathrm{CD}$), and its
performance improves consistently across all tasks as more views are
provided—from 1 to 8 views, novel-view depth $\mathrm{Rel}$ drops from
$2.768$ to $0.442$, $\mathrm{LPIPS}$ drops from $0.1638$ to $0.0602$, 3D
$\mathrm{CD}$ drops from $0.0141$ to $0.0049$, and pose $\mathrm{AUC@30}$
rises from $93.084$ (2 views) to $95.168$ (8 views).
Compared with the baseline RnG~\cite{rng}, CountRnG outperforms RnG on
every metric under all view counts.
In particular, CountRnG with only 2 input views already achieves higher
pose accuracy than RnG with 8 input views ($93.084$ vs.\ $87.369$ in
$\mathrm{AUC@30}$), and CountRnG with 4 input views surpasses 8-view RnG
across all five tasks ($94.511$ vs.\ $87.369$ in pose $\mathrm{AUC@30}$,
$0.419$ vs.\ $0.535$ in source-view depth $\mathrm{Rel}$,
$0.539$ vs.\ $0.595$ in novel-view depth $\mathrm{Rel}$, $0.0740$ vs.\
$0.0858$ in $\mathrm{LPIPS}$, and $0.0057$ vs.\ $0.0060$ in 3D
$\mathrm{CD}$).

\begin{figure*}[htb!]
  \centering
  \begin{minipage}{\textwidth}
  \includegraphics[width=\linewidth]{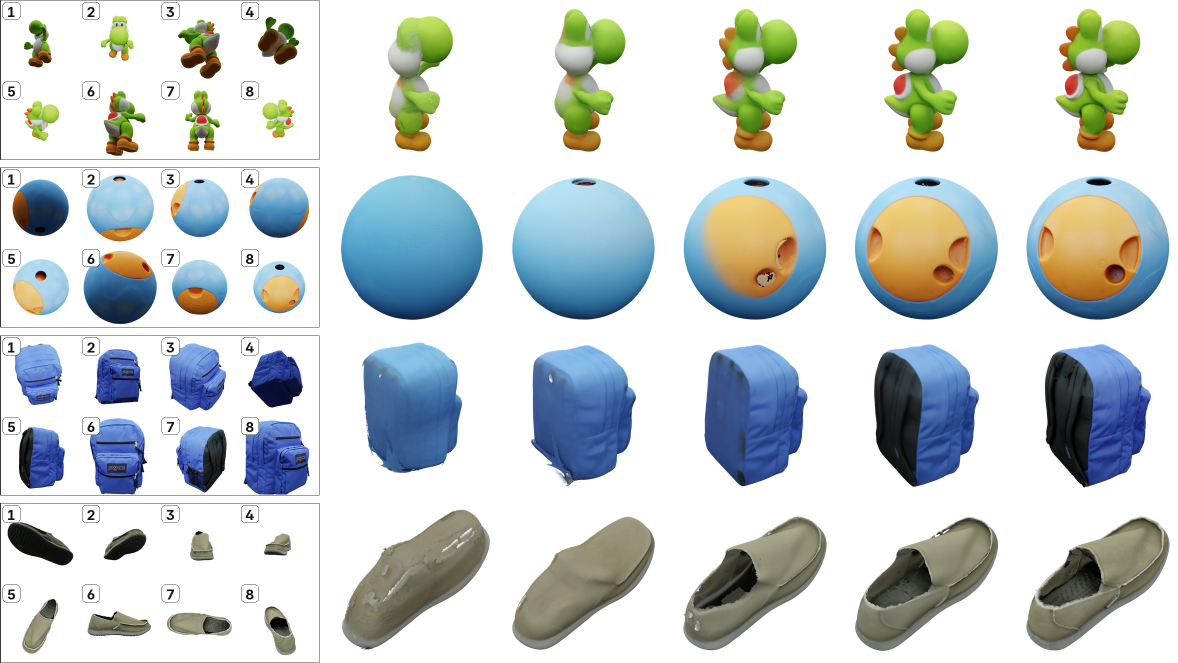}\\[2pt]
  {\small%
  \makebox[\linewidth][l]{%
    \hspace{0.13546\linewidth}\makebox[0pt][c]{Input views}%
    \hspace{0.21380\linewidth}\makebox[0pt][c]{1 input view}%
    \hspace{0.14564\linewidth}\makebox[0pt][c]{2 input views}%
    \hspace{0.14565\linewidth}\makebox[0pt][c]{4 input views}%
    \hspace{0.14565\linewidth}\makebox[0pt][c]{8 input views}%
    \hspace{0.14565\linewidth}\makebox[0pt][c]{GT}%
  }}
  \end{minipage}
  \caption{\textbf{3D reconstruction with different numbers of input
    views.} Each row shows one object from GSO. The left column shows
    its eight input images; with $N$ input views, CountRnG is given the
    first $N$ unposed images. All reconstructions of an object are
    rendered from the same viewpoint. With one or two input views,
    CountRnG already recovers the overall shape, and more input views
    add texture and geometric details to the regions that fewer views
    do not observe.}
  \label{fig:supp_num_input_views}
\end{figure*}

Figure~\ref{fig:supp_num_input_views} qualitatively illustrates how
CountRnG reconstructs 3D objects as the number of input views increases
from 1 to 8.
With only 1 or 2 input views, our model already recovers the overall 3D
shape and visible appearance of each object, while regions that are not
yet observed remain smooth.
As the input views increase to 4 and 8, these previously unseen regions
become observed, and CountRnG integrates the additional views to recover
sharp textures and fine geometric structures—for example, progressively
reconstructing the occluded red shell and spikes on the back of the toy
dinosaur (row 1) to closely match the ground truth.

\subsection{More Visualization Results}
\label{sec:supp_more_vis}
\begin{figure*}[htb!]
  \centering
  \includegraphics[width=\textwidth]{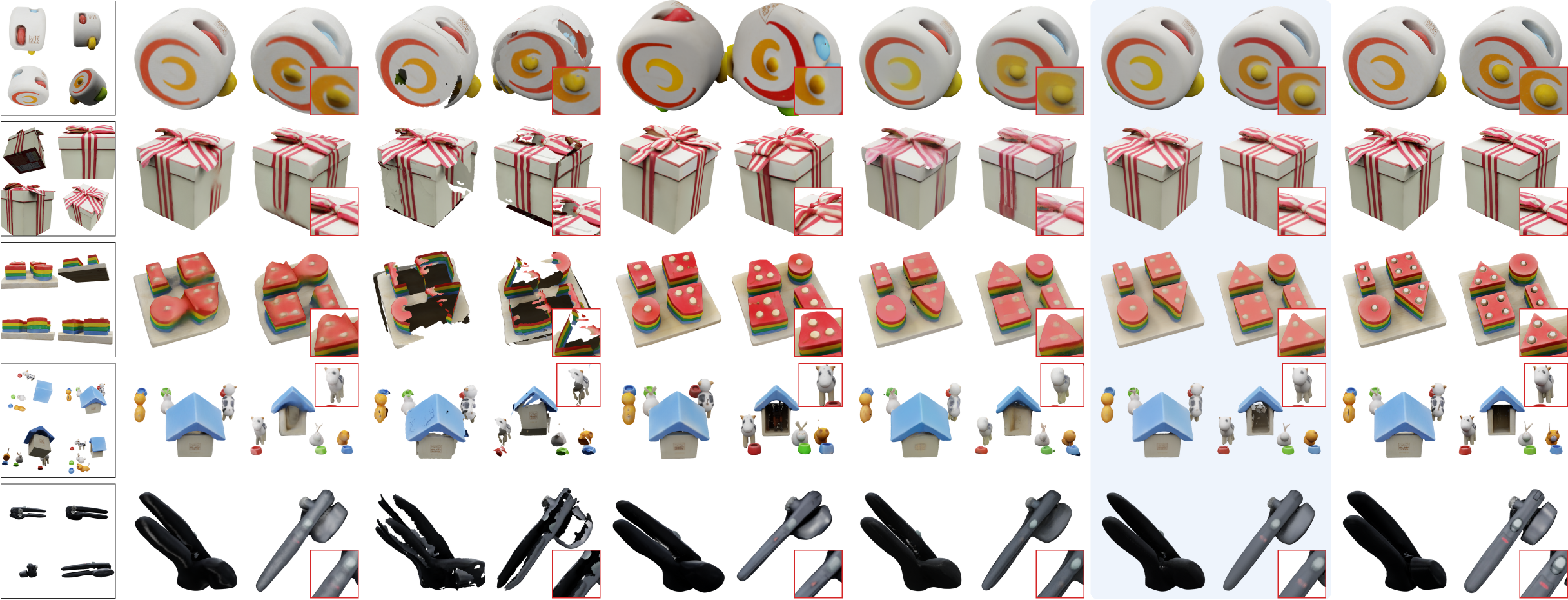}\\[2pt]
  {\small%
  \makebox[\textwidth][l]{%
    \hspace{0.03701\textwidth}\makebox[0pt][c]{Input}%
    \hspace{0.11801\textwidth}\makebox[0pt][c]{LSRM}%
    \hspace{0.15419\textwidth}\makebox[0pt][c]{VGGT-$\Omega$}%
    \hspace{0.15419\textwidth}\makebox[0pt][c]{ReconViaGen}%
    \hspace{0.15420\textwidth}\makebox[0pt][c]{RnG}%
    \hspace{0.15419\textwidth}\makebox[0pt][c]{\textbf{Ours}}%
    \hspace{0.15420\textwidth}\makebox[0pt][c]{GT}%
  }}
  \caption{\textbf{More visual comparisons of reconstructed 3D objects between
    our method and previous approaches.}}
  \label{fig:supp_qual_pointcloud}
\end{figure*}

\begin{figure*}[htb!]
  \centering
  \includegraphics[width=0.95\textwidth]{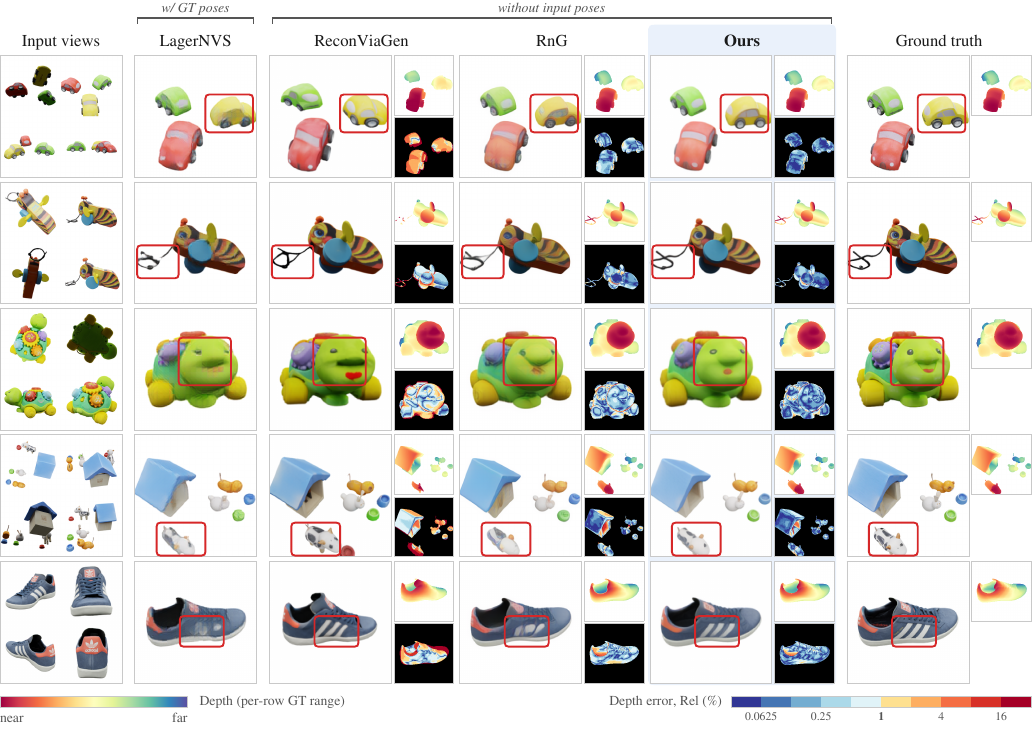}
  \caption{\textbf{More qualitative comparisons of novel view synthesis
    and novel view depth on GSO.} For each method, we show the rendered
    novel view (large), the predicted depth (top right), and the depth
    error (bottom right). In the error maps, blue denotes relative errors
    below 1\%, and yellow to red denotes larger errors. LagerNVS predicts
    RGB only, so its depth is not shown.}
  \label{fig:supp_qual_nvs}
\end{figure*}

Figs.~\ref{fig:supp_qual_pointcloud} and~\ref{fig:supp_qual_nvs} show
more visual comparisons of 3D reconstruction, novel view synthesis, and depth estimation on GSO, complementing Figs.~\ref{fig:qual_nvs} and~\ref{fig:qual_pointcloud} in Sec.~\ref{sec:exp_comparison} of the
main paper.
Consistent with our findings in the main paper,
VGGT-$\Omega$~\cite{vggtomega} reconstructs only the surfaces visible in
the four input views and leaves unobserved regions empty, whereas our
model recovers complete 3D objects
(Fig.~\ref{fig:supp_qual_pointcloud}).
The generative method ReconViaGen~\cite{reconviagen} produces complete
shapes, but it often hallucinates details that do not match the inputs,
such as adding a red mouth to the green turtle in
Fig.~\ref{fig:supp_qual_nvs} (row 3), and incurs large depth errors.
Finally, while RnG~\cite{rng} and
LagerNVS~\cite{lagernvs} tend to blur fine textures such as the white
stripes on the sneaker in Fig.~\ref{fig:supp_qual_nvs} (row 5), CountRnG
preserves sharp appearance details and achieves the lowest depth errors.
These results further confirm the effectiveness of the proposed method.

\subsection{Ablation Study Details}
\label{sec:supp_ablation}
Due to space constraints, Tab.~\ref{tab:ablation_study} in Sec.~\ref{sec:ablation} of the main paper reports
one primary metric for each task ($\mathrm{AUC@30}$ for pose,
$\mathrm{Rel}$ for novel-view depth, and $\mathrm{LPIPS}$ for novel view
synthesis).
In Tab.~\ref{tab:supp_ablation_study}, we provide the full ablation results
across all evaluation metrics, which show consistent trends with the
findings in the main paper.

\begin{table*}[ht]
\centering
\caption{\textbf{Full ablation study results.} For each ablation, only
the indicated component is varied; remaining components use the best
configuration from the preceding ablation groups. \textbf{Bold} marks
the best metric within each group.}
\label{tab:supp_ablation_study}
\setlength{\tabcolsep}{6pt}
\renewcommand{\arraystretch}{1.2}
\resizebox{0.92\textwidth}{!}{%
\begin{tabular}{l l|ccc|cc|ccc}
\toprule
 & & \multicolumn{3}{c|}{\textbf{Source View Pose}} &
\multicolumn{2}{c|}{\textbf{Novel View Depth}} &
\multicolumn{3}{c}{\textbf{Novel View Synthesis}} \\
\textbf{Ablation} & \textbf{Variant} &
RA@5$\uparrow$ & RT@5$\uparrow$ & AUC@30$\uparrow$ &
Rel$\downarrow$ & a1$\uparrow$ &
PSNR$\uparrow$ & SSIM$\uparrow$ & LPIPS$\downarrow$ \\
\midrule
\multirow{2}{*}{\textit{RGB head}}
  & MLP         & \textbf{89.5} & \textbf{89.7} & 89.0 & 1.30 & 99.49 & 24.31 & 0.876 & 0.165 \\
  & RAE decoder & 89.3 & \textbf{89.7} & \textbf{89.7} & \textbf{1.08} & \textbf{99.65} & \textbf{24.87} & \textbf{0.887} & \textbf{0.117} \\
\midrule
\multirow{3}{*}{\textit{Supervision space}}
  & Latent only    & \textbf{89.3} & 89.3 & 88.2 & 1.49 & 99.41 & 22.56 & 0.868 & 0.179 \\
  & Latent + image & 87.8 & 88.0 & 86.8 & 1.53 & 99.35 & 24.35 & 0.879 & 0.127 \\
  & Image only     & \textbf{89.3} & \textbf{89.7} & \textbf{89.7} & \textbf{1.08} & \textbf{99.65} & \textbf{24.87} & \textbf{0.887} & \textbf{0.117} \\
\midrule
\multirow{2}{*}{\textit{Depth head}}
  & MLP         & \textbf{89.3} & \textbf{89.7} & \textbf{89.7} & 1.08 & 99.65 & 24.87 & 0.887 & 0.117 \\
  & DPT decoder & 87.6 & 88.4 & 88.2 & \textbf{0.76} & \textbf{99.80} & \textbf{25.17} & \textbf{0.890} & \textbf{0.115} \\
\midrule
\multirow{2}{*}{\textit{Two-level supervision}}
  & $\mathcal{L}_{\mathrm{img}}$ & 87.6 & 88.4 & 88.2 & 0.76 & 99.80 & 25.17 & 0.890 & 0.115 \\
  & $\mathcal{L}_{\mathrm{img}} + \mathcal{L}_{\mathrm{align}}$ & \textbf{88.8} & \textbf{90.0} & \textbf{89.5} & \textbf{0.73} & \textbf{99.81} & \textbf{25.43} & \textbf{0.892} & \textbf{0.112} \\
\midrule
\multirow{2}{*}{\textit{vs.\ Baseline}}
  & Ours (full)    & \textbf{88.8} & \textbf{90.0} & \textbf{89.5} & \textbf{0.73} & \textbf{99.81} & \textbf{25.43} & \textbf{0.892} & \textbf{0.112} \\
  & RnG (baseline) & 84.0 & 83.0 & 85.4 & 0.77 & \textbf{99.81} & 24.70 & 0.888 & 0.141 \\
\bottomrule
\end{tabular}%
}
\end{table*}
\section{Limitations}
\label{sec:limitations}
\noindent\textbf{Scope of the Equivalent-Sample Law.}
Due to compute constraints, we empirically evaluate our Equivalent-Sample
Law on the proposed network architecture at a fixed model size $N$.
Future work can further explore this law across broader network
architectures and empirically verify the model-size extension derived in
Eq.~\eqref{eq:law_n} of the main paper across different model scales.

\noindent\textbf{Multi-view geometry accumulation.}
Although CountRnG predicts consistent per-view appearance and geometry
from viewpoint queries, obtaining a complete 3D reconstruction still
requires accumulating these per-view predictions across views with
post-processing (Sec.~\ref{sec:supp_mesh}).
A promising direction for future work is to go beyond per-view
predictions and learn an implicit 3D representation within our unified
network that can be directly decoded into a complete 3D point cloud or
mesh.

\section{Fitted Equivalent-Sample Law}
\label{sec:supp_fitted_law}

Section~\ref{sec:exp_use} of the main paper reports our fitted scaling law after the
learning-rate cooldown.
For completeness, here we provide both the constant-learning-rate law and
the post-cooldown law.
Both laws share the same equivalent samples $D_{\mathrm{eq}}$ in Eq.~\eqref{eq:fitted_deq}
of the main paper:
\begin{equation}
\begin{aligned}
  D_{\mathrm{eq}} &= \frac{BS}{1 + B/B_{\mathrm{crit}}},\\
  B_{\mathrm{crit}} &= 57.1\,(D_{\mathrm{eq}}/D_0)^{0.737},
\end{aligned}
\label{eq:supp_fitted_deq}
\end{equation}
where $B$ is the batch size, $S$ is the number of training steps,
$B_{\mathrm{crit}}$ is the critical batch size, and $D_0 = 0.32$M
samples.
At a constant learning rate, the fitted law in Eq.~\eqref{eq:law} of the main paper
is
\begin{equation}
\begin{aligned}
  t_{\mathrm{NVS}}   &= 0.0611 + 0.0840\,(D_{\mathrm{eq}}/D_0)^{-0.278},\\
  t_{\mathrm{depth}} &= 0.142 + 0.954\,(D_{\mathrm{eq}}/D_0)^{-0.196},\\
  t_{\mathrm{pose}}  &= 2.68 + 18.1\,(D_{\mathrm{eq}}/D_0)^{-0.206},
\end{aligned}
\label{eq:supp_fitted_const}
\end{equation}
and after the cooldown, the fitted law in Eq.~\eqref{eq:fitted_cool} of the main paper is
\begin{equation}
\begin{aligned}
  t^{\mathrm{cool}}_{\mathrm{NVS}}
    &= 0.0599 + 0.0707\,(D_{\mathrm{eq}}/D_0)^{-0.278},\\
  t^{\mathrm{cool}}_{\mathrm{depth}}
    &= 0.142 + 0.662\,(D_{\mathrm{eq}}/D_0)^{-0.196},\\
  t^{\mathrm{cool}}_{\mathrm{pose}}
    &= 10.9\,(D_{\mathrm{eq}}/D_0)^{-0.206},
\end{aligned}
\label{eq:supp_fitted_cool}
\end{equation}
where $t$ denotes LPIPS, $\mathrm{Rel}$, and $100 - \mathrm{AUC@30}$ for
novel view synthesis, depth, and pose, respectively.
The two laws in Eqs.~\eqref{eq:supp_fitted_const}
and~\eqref{eq:supp_fitted_cool} are related by the cooldown term in
Eq.~\eqref{eq:cool} of the main paper, with fitted $(\delta_k, \rho_k) = (0.0012,
0.158)$, $(0, 0.306)$, and $(2.68, 0.400)$ for novel view synthesis,
depth, and pose.

\section{More Experimental Details}
\label{sec:supp_details}
\subsection{Training and Evaluation Data}
\label{sec:supp_data}
\noindent\textbf{Data for the main experiments.}
We follow the dataset and rendering setup of RnG~\cite{rng}, training on
113.5K Objaverse~\cite{objaverse} objects (from the LVIS subset and the
filtered list of LGM~\cite{lgm}) and evaluating on all 1,030 objects of
GSO~\cite{gso_dataset}.
Each object is normalized into a unit cube centered at the origin and
rendered from 25--40 random viewpoints at distances in $[1.5, 2.2]$ with
a $40^\circ$ field of view aimed at the origin.
Each training sample randomly draws 4 source views and 3 target views per
object, while evaluation uses the fixed split of 4 source views and 10
target views from RnG across all methods.
All poses, depths, and point clouds are expressed in a normalized
coordinate frame where the first source camera is placed at $(0, 0, -1)$
with the identity rotation and the object center lies at the origin.

\noindent\textbf{Data for the transfer experiment.}
The \textit{New resolution \& data} trajectory in Tab.~\ref{tab:transfer} of the main paper
differs from the source runs used to fit the law in resolution, object
distribution, and rendering setup.
First, like our main model in Tab.~\ref{tab:main_comparison}, this trajectory uses a
$256\times256$ resolution instead of $448\times448$ and is trained on a
new set of 108,346 Objaverse objects, 59\% of which are not in our source
training data.
Second, to better reflect real-world captures, the training data are
rendered with three changes relative to the source setup:
(1) each object has its own field of view sampled between $40^\circ$ and
$75^\circ$ instead of a fixed $40^\circ$, as real cameras differ in focal
length;
(2) the cameras no longer aim exactly at the object center, with the
optical axis deviating from it by up to $8.2^\circ$; and
(3) training adds random in-plane camera rotations of up to
$\pm 10^\circ$, as handheld cameras are rarely level.
For evaluation, the 1,030 GSO objects are re-rendered under the same
settings.
Despite these shifts in resolution, object distribution, and rendering,
reusing the source-fitted $(b_0, \kappa)$ and $\gamma_k$ while refitting
only $E_k$ and $C_k$ still accurately predicts later checkpoints (Tab.~\ref{tab:transfer}
of the main paper). This result confirms that adapting the law to a new resolution or dataset requires only a single short trajectory. 

\subsection{Implementation Details}
\label{sec:supp_impl}
We initialize our network with the pretrained weights of VGGT~\cite{vggt}
and RAE~\cite{rae}.
For the training objective in Eqs.~\eqref{eq:img} and~\eqref{eq:loss} of the main paper, we set
$\lambda_{\mathrm{img}}=1$, $\lambda_{\mathrm{perc}}=0.5$,
$\lambda_{\mathrm{align}}=0.5$, $\lambda_{\mathrm{depth}}=0.2$, and
$\lambda_{\mathrm{cam}}=1$, where $\mathcal{L}_{\mathrm{perc}}$ uses
VGG-19 features~\cite{chen2017photographic} and
$\mathcal{L}_{\mathrm{depth}}$ and $\mathcal{L}_{\mathrm{cam}}$ follow
RnG~\cite{rng} and VGGT~\cite{vggt}.
To prevent early collapse to a white background, the MSE term in Eq.~\eqref{eq:img}
of the main paper is computed on foreground pixels (opacity $>0.5$) plus
$10^{-3}$ times the full-image MSE during the first 10K steps, and over
the full image thereafter.
We optimize the model using AdamW ($\beta_1=0.9$, $\beta_2=0.95$,
$\epsilon=10^{-8}$, weight decay $0.05$) with gradient clipping at a
maximum norm of $1.0$, bf16 mixed precision, and gradient checkpointing.
During the cooldown phase from step $s_{\mathrm{c}}$ to the final step
$S$, the learning rate $\eta(s)$ at step $s$ decays from the peak learning
rate $\eta_{\mathrm{peak}}$ to zero following the $1-\sqrt{\cdot}$
schedule~\cite{hagele2024scaling}:
\begin{equation}
  \eta(s) = \eta_{\mathrm{peak}}\left(1 -
    \sqrt{\frac{s - s_{\mathrm{c}}}{S - s_{\mathrm{c}}}}\,\right),
  \quad s_{\mathrm{c}} \le s \le S.
  \label{eq:supp_cooldown}
\end{equation}
All our code and models will be released to
facilitate reproduction and benefit the 3D vision community.

\subsection{Scaling-Law Fitting Details}
\label{sec:supp_fit}
We fit all constant-learning-rate and post-cooldown scaling laws using the
same objective~\cite{schaipp2026}, minimizing the Huber loss on the
logarithmic residuals between the predicted error $\hat{t}_{k,i}$ and
measured error $t_{k,i}$ of task $k$ across fitted checkpoints $i$:
\begin{equation}
  \mathcal{L}_{\mathrm{fit}} = \sum_{i}
    H_{\epsilon_k}\bigl(\ln \hat{t}_{k,i} - \ln t_{k,i}\bigr),
  \label{eq:supp_huber}
\end{equation}
where $H_{\epsilon}(r) = r^2 / 2$ for $|r| \le \epsilon$ and
$\epsilon(|r| - \epsilon / 2)$ otherwise, and the threshold $\epsilon_k$
is set to the relative checkpoint noise of task $k$.
In Eq.~\eqref{eq:law} of the main paper, the shared parameters $(b_0, \kappa)$ are
first fitted on novel view synthesis together with its $(E_k, C_k, \gamma_k)$,
and then held fixed when fitting $(E_k, C_k, \gamma_k)$ for depth and pose.
All parameters are optimized with L-BFGS-B from multiple random
initializations, and the solution with the lowest loss is retained.

\subsection{3D Reconstruction Details}
\label{sec:supp_mesh}
In this section, we describe how we obtain a complete 3D reconstruction
from the per-view predictions of our model.

\noindent\textbf{Per-view prediction and point filtering.}
Given $N$ unposed input images, our camera head first estimates their
camera poses.
We then query the model at both these input views (using the estimated
poses) and novel views around the object to predict an RGB image, a point map, and a
confidence map for each view.
In each view, following RnG~\cite{rng}, we discard white background pixels
and remove the lowest-confidence 3\% of foreground points.
To suppress noisy predictions along object edges, we further erode the
foreground mask by 2 pixels at the outer boundary and 1 pixel around
interior background pixels.
Following DUSt3R~\cite{dust3r}, we also apply cross-view filtering to
remove any point that lies in front of a higher-confidence surface
observed from another view.

\noindent\textbf{Surface fusion and Poisson meshing.}
Because points accumulated across views overlap in multiple layers, we
next fuse them into a single clean surface.
Specifically, we estimate a local surface normal for each point, filter
out isolated outliers and redundant grazing-angle points, and smooth the
remaining point positions and colors within their local neighborhoods
(giving higher weights to frontal observations).
Finally, we apply screened Poisson surface reconstruction to the fused
points and normals, trim extrapolated mesh vertices far from the point
cloud, and transfer colors from the nearest points to the mesh vertices.

\subsection{Evaluation Protocol}
\label{sec:supp_eval}
We evaluate our method on camera pose estimation, depth estimation, novel
view synthesis, and complete 3D reconstruction, as well as the prediction
error of the scaling laws.
Below we introduce the evaluation metrics for each task in detail.

\noindent\textbf{Pose.}
For each pair of source views, we compare the predicted relative rotation
and translation $(\hat{\mathbf{R}}, \hat{\mathbf{t}})$ against the ground
truth $(\mathbf{R}, \mathbf{t})$ by computing the rotation angle error
$e_{\mathrm{R}}$ and translation direction error $e_{\mathrm{t}}$ (in
degrees)~\cite{vggt}:
\begin{equation}
\begin{aligned}
  e_{\mathrm{R}} &= \arccos\frac{\operatorname{tr}(
    \hat{\mathbf{R}}\mathbf{R}^{\top}) - 1}{2},\\
  e_{\mathrm{t}} &= \arccos\frac{|\hat{\mathbf{t}}^{\top}\mathbf{t}|}
    {\|\hat{\mathbf{t}}\|\,\|\mathbf{t}\|}.
\end{aligned}
  \label{eq:supp_pose_err}
\end{equation}
$\mathrm{RA@}\tau$ and $\mathrm{RT@}\tau$ (also known as
$\mathrm{RRA@}\tau$ and $\mathrm{RTA@}\tau$) denote the percentages of
rotation and translation errors below a threshold $\tau$ ($\tau = 5^\circ$
in Tab.~\ref{tab:main_comparison} of the main paper), and $\mathrm{AUC@30}$ is the area under the
accuracy curve up to $30^\circ$:
\begin{equation}
  \mathrm{AUC@30} = \frac{1}{30}\int_{0}^{30}\mathrm{Acc}(\tau)\,d\tau,
  \label{eq:supp_auc}
\end{equation}
where $\mathrm{Acc}(\tau)$ is the percentage with
$\max(e_{\mathrm{R}}, e_{\mathrm{t}}) < \tau$.

\noindent\textbf{Depth.}
Over the set $\Omega$ of foreground pixels with valid ground-truth depth
($d_p > 0$), we compare the predicted depth $\hat{d}_p$ with the
ground-truth depth $d_p$ using the absolute relative error
($\mathrm{Rel}$) and threshold accuracy ($\mathrm{a1}$, \ie,
$\delta < 1.25$):
\begin{equation}
\begin{aligned}
  \mathrm{Rel} &= \frac{1}{|\Omega|}\sum_{p \in \Omega}
    \frac{|\hat{d}_p - d_p|}{d_p},\\
  \mathrm{a1} &= \frac{1}{|\Omega|}\sum_{p \in \Omega}
    \mathbf{1}\Bigl[\max\Bigl(\frac{\hat{d}_p}{d_p},
    \frac{d_p}{\hat{d}_p}\Bigr) < 1.25\Bigr],
\end{aligned}
\label{eq:supp_depth}
\end{equation}
where $\mathbf{1}[\cdot]$ is the indicator function, and both metrics are
reported as percentages.

\noindent\textbf{Novel view synthesis.}
For a predicted target image $\hat{\mathbf{I}}$ and ground-truth image
$\mathbf{I}$ in $[0, 1]$, we compute $\mathrm{PSNR}$, $\mathrm{SSIM}$,
and $\mathrm{LPIPS}$ over the full image.
$\mathrm{PSNR}$ is defined as
$-10\log_{10}\mathrm{MSE}(\hat{\mathbf{I}}, \mathbf{I})$, where
$\mathrm{MSE}$ is the mean squared error over all pixels and RGB channels.
$\mathrm{SSIM}$ measures structural similarity over local $11\times11$
Gaussian windows:
\begin{equation}
  \mathrm{SSIM}(\hat{\mathbf{I}}, \mathbf{I}) =
    \frac{(2\mu_{\hat{I}}\mu_{I} + c_1)(2\sigma_{\hat{I}I} + c_2)}
    {(\mu_{\hat{I}}^2 + \mu_{I}^2 + c_1)
     (\sigma_{\hat{I}}^2 + \sigma_{I}^2 + c_2)},
  \label{eq:supp_ssim}
\end{equation}
where $\mu$, $\sigma^2$, and $\sigma_{\hat{I}I}$ are the local means,
variances, and covariance, $c_1 = 0.01^2$, and $c_2 = 0.03^2$.
$\mathrm{LPIPS}$ measures perceptual distance in the feature space of a
pretrained VGG network:
\begin{equation}
\begin{aligned}
  \mathrm{LPIPS}(\hat{\mathbf{I}}, \mathbf{I}) = {}
    & \sum_{l}\frac{1}{H_l W_l}\sum_{h, w}\\
    & \bigl\|\mathbf{w}_l \odot
      (\tilde{\mathbf{f}}^{l}_{hw}(\hat{\mathbf{I}}) -
       \tilde{\mathbf{f}}^{l}_{hw}(\mathbf{I}))\bigr\|_2^2,
\end{aligned}
\label{eq:supp_lpips}
\end{equation}
where $\tilde{\mathbf{f}}^{l}(\hat{\mathbf{I}})$ and
$\tilde{\mathbf{f}}^{l}(\mathbf{I})$ are channel-normalized feature maps
of size $H_l\times W_l$ at layer $l$, and $\mathbf{w}_l$ are the learned
channel weights.

\noindent\textbf{Complete 3D.}
Given the predicted point cloud $\hat{\mathcal{X}}$ and the ground-truth
point cloud $\mathcal{X}$, we evaluate complete 3D geometry using the
symmetric Chamfer Distance ($\mathrm{CD}$):
\begin{equation}
\begin{aligned}
  \mathrm{CD} = {} & \frac{1}{2|\hat{\mathcal{X}}|}
    \sum_{\hat{\mathbf{x}} \in \hat{\mathcal{X}}}
    \min_{\mathbf{x} \in \mathcal{X}}\|\hat{\mathbf{x}} - \mathbf{x}\|_2\\
  & + \frac{1}{2|\mathcal{X}|}\sum_{\mathbf{x} \in \mathcal{X}}
    \min_{\hat{\mathbf{x}} \in \hat{\mathcal{X}}}
    \|\mathbf{x} - \hat{\mathbf{x}}\|_2,
\end{aligned}
\label{eq:supp_cd}
\end{equation}
which averages the nearest-neighbor Euclidean distances between the two
point clouds in both directions.

\noindent\textbf{Prediction error of the scaling laws.}
To evaluate the scaling laws in Tabs.~\ref{tab:additive}--\ref{tab:transfer} of the main paper, we compute
the absolute relative error ($\mathrm{ARE}$) between the predicted metric
$\hat{m}$ and the measured metric $m$:
\begin{equation}
  \mathrm{ARE} = \frac{|\hat{m} - m|}{m},
  \label{eq:supp_are}
\end{equation}
reported as a percentage.

\end{document}